\documentclass[letterpaper]{article} 
\IfFileExists{arxiv/aaai2027.sty}{
  \usepackage[preprint]{arxiv/aaai2027}
  \newcommand{\fatesourcepath}{arxiv/}
}{
  \usepackage[preprint]{aaai2027}
  \newcommand{\fatesourcepath}{}
}

\usepackage[hyphens]{url}  
\usepackage{graphicx} 
\usepackage{natbib}  
\usepackage{caption} 
\usepackage[protrusion=false]{microtype}
\usepackage{amsmath}
\usepackage{amssymb}
\usepackage{booktabs}
\usepackage{array}
\usepackage{tabularx}
\usepackage{algorithm}
\usepackage{algorithmic}

\newcommand{\method}{FATE}
\makeatletter
\newcommand{\faterows}[1]{\@@input \fatesourcepath tables/#1.tex }
\makeatother

\newcommand{\depthpair}[2]{\hbox to 8em{#1\hfil/\hfil#2}}
\newtheorem{theorem}{Theorem}
\newtheorem{proposition}{Proposition}
\newcolumntype{Y}{>{\centering\arraybackslash}X}

\title{\method: Finetuning Vision Foundation Models to Unleash the\\ Unified Test-Time Learning Ability}
\author{
    Deyu Chen\textsuperscript{\rm 1}\equalcontrib,
    Guohao Chen\textsuperscript{\rm 2}\equalcontrib,
    Shuaicheng Niu\textsuperscript{\rm 2}\equalcontrib,
    Qing Du\textsuperscript{\rm 1}\corresponding,
    Mingkui Tan\textsuperscript{\rm 1,\rm 3}\corresponding
}
\affiliations{
    \textsuperscript{\rm 1}South China University of Technology\\
    \textsuperscript{\rm 2}Nanyang Technological University\\
    \textsuperscript{\rm 3}Pazhou Laboratory\\
    \{deyuchen, mingkuitan\}@mail.scut.edu.cn, guohao.chen@ntu.edu.sg
}

\begin{document}
\microtypesetup{activate=false}

\maketitle

\begin{abstract}

Vision foundation models (VFMs) transfer well across tasks, but they still fail under unforeseen distribution shifts. Source-free test-time adaptation (TTA) could close this gap, yet existing objectives are tied to task-specific outputs, confidence rules, or augmentation assumptions, making them hard to reuse across classification, detection, depth estimation, and other VFM applications.
We present \method{}: \textbf{F}oundation-model \textbf{A}daptation with \textbf{T}ask-aligned int\textbf{E}rfaces. Our key insight is that stochastic depth can be turned from a training regularizer into a task-agnostic test-time learning signal. By keeping stochastic depth active during downstream finetuning, each sampled path becomes a task-trained probe. At test time, disagreement between the full path and a sampled path reveals sensitivity to the target shift. FATE converts heterogeneous task outputs into comparable task-aligned distributions and minimizes a unified detached anchor-to-probe KL objective, adapting shared VFM parameters for subsequent full-path predictions.
Our analysis shows how source preparation controls cross-path mismatch and identifies FATE--target gradient alignment as a condition for local improvement. Across 4 VFMs, 4 downstream tasks, and \textbf{\textit{106}} domain shifts, FATE demonstrates a unified and effective test-time learning capability for vision foundation models.

\end{abstract}

\begin{links}
    \link{Code}{https://github.com/Davy-Chendy/FATE}
\end{links}

\section{Introduction}

Vision foundation models (VFMs) have become transferable backbones for a broad range of visual applications \cite{simeoni2025dinov3, oquab2024dinov2, bao2021beit, zhou2021ibot}. Through labeled downstream adaptation, they support classification, semantic segmentation, object detection, and depth estimation, spanning image-, region-, and pixel-level prediction with heterogeneous output structures. Despite this versatility, VFMs remain sensitive to unforeseen distribution shifts arising from changes in weather, sensors, illumination, styles, viewpoints, and scenes in applications such as autonomous driving and robotic perception, creating a last-mile robustness gap that hinders their reliable deployment.

Source-free test-time adaptation (TTA)~\cite{wang2021tent,niu2022eata,lee2024deyo,liang2023ttasurvey} addresses this gap by updating the deployed model using an unlabeled target stream. However, existing learning signals commonly rely on task-specific assumptions: entropy minimization \cite{wang2021tent, niu2022eata, niu2023sar, niu2026adapt}  requires normalized predictive distributions over predefined prediction units, pseudo-labeling \cite{goyal2022test, iwasawa2021test, chen2022contrastive} requires task-dependent confidence and selection rules, and augmentation consistency \cite{zhang2021memo, wang2022cotta, niu2025spa, tan2025uncertainty} requires task-valid invariances and correspondences between outputs. These assumptions do not transfer directly across heterogeneous task outputs. 

Consequently, while current VFMs support diverse downstream tasks, they still lack a unified capability to learn from unlabeled data at test time. We are therefore interested in \textit{whether the task generality of VFMs can be extended to test-time learning through a common learning interface}—one that can operate across heterogeneous task outputs while remaining grounded in each task’s native supervision.

The need for such an interface that is both transferable in form and task-relevant points us to labeled downstream finetuning. Foundation pretraining offers general visual representations but does not provide the supervision and output structure of a particular downstream task, whereas deployment exposes target inputs without task labels or source data. Downstream finetuning is therefore the last routine stage at which the pretrained backbone, native task head, output units, and task labels are jointly available, enabling a common preparation grounded in each task's own supervision. We therefore ask: \emph{Can labeled downstream finetuning prepare a task-relevant TTA signal that remains observable at deployment, when only unlabeled target inputs are available?}

We answer this question with \textbf{\method{}}, short for \textbf{F}oundation-model \textbf{A}daptation with \textbf{T}ask-aligned int\textbf{E}rfaces, which uses labeled downstream finetuning to prepare sampled paths for subsequent source-free adaptation. Concretely, FATE keeps stochastic depth active throughout finetuning, repeatedly samples computation paths, and trains each sampled path with the supervised objective native to the downstream task. This supervision prepares the sampled paths as task-relevant probes despite using different internal computations. After finetuning, the deterministic full path is restored as the deployed predictor and evaluated for source-task performance.

At deployment, FATE turns the disagreement between the full path and a prepared sampled path on the same input into an observable label-free signal. This pairing is informative because sharing both the input and task head preserves visual content and corresponding prediction units, thus their disagreement exposes sensitivity to the computation paths. In FATE, we detach the full-path prediction as a strong task-related anchor and treat the sampled-path prediction as its probe. We then apply predefined task readouts to map native outputs into \emph{task-conditioned, comparable distributions}, enabling a common anchor-to-probe KL objective across tasks.

FATE exploits the \emph{cross-path relation} enforced by each task's labeled source supervision as a unified test-time learning signal across heterogeneous tasks. This signal remains task-conditioned because the native objective directly trains sampled paths and using common labels further constrain the expected source-side mismatch. On unlabeled target inputs, the unified anchor-to-probe KL objective seeks to recover this source-supported relation when distribution shift incurs differential path responses. Its probe-side gradient updates shared parameters used by subsequent full-path predictions.

We further analyze when this unified test-time learning signal yields a locally beneficial update for the target task. Specifically, we separate the gradient contribution caused by path mismatch already present before deployment from that caused by the paths' differential response to target shift. We show that source preparation controls the pre-existing mismatch component. Under standard smoothness conditions, positive FATE--target gradient alignment makes the FATE update a local target-descent direction at a suitable step size. Controlled diagnostics (Figure~\ref{fig:stochastic-interfaces}) examine this chain through sampled-path task performance, fixed-checkpoint gradient alignment, and stateful online adaptation.

\textbf{Main Novelty and Contributions.} \textbf{1)} we formulate the problem of unified test-time learning for VFMs and propose FATE, which prepares stochastic paths during downstream finetuning and applies a unified anchor-to-probe KL objective through task readouts, thereby extending the task generality of VFMs to test-time learning with a common interface. \textbf{2)} We mathematically and empirically characterize when FATE yields a target-compatible reliable update. Our theory identifies finetuning as key to bounding the gradient component of FATE, while controlled diagnostics connect finetuning to path competence, gradient alignment, and adaptation performance. \textbf{3)} Extensive experiments across four VFMs, four downstream tasks, and 106 domain shifts demonstrate the broad effectiveness of FATE across visual applications.

\section{Related Work}

\begingroup
\microtypesetup{expansion=true}
\looseness=-1
\noindent\textbf{Source-Free Test-Time Adaptation.}
Source-free TTA updates a deployed model from an unlabeled target stream without
revisiting source data~\cite{niu2026selfimproving}. Existing methods derive learning signals from
normalization parameters, predictive uncertainty \cite{niu2022eata, zhang2025come}, pseudo-labels \cite{iwasawa2021test}, augmented or
temporal consistency \cite{zhang2021memo, wang2022cotta, dobler2023robust, chenzerosiam}, and regularized online updates \cite{niu2022eata}. Their construction
nevertheless depends on how a task defines predictive distributions,
confidence, valid transformations, and corresponding output units.
A related approach, EATA-C~\cite{tan2025uncertainty}, uses stochastic depth
at test time to sample subnetworks for minimizing epistemic uncertainty,
but focuses on confidence calibration with min-max entropy regularization
and remains limited to classification.
FATE instead asks whether labeled downstream finetuning can prepare a
task-conditioned signal that remains observable from unlabeled target inputs.

\noindent\textbf{Adaptation across Heterogeneous Visual Outputs.}
Image classification \cite{wang2021tent} exposes one categorical distribution per image, whereas
segmentation~\cite{xu2026spda}, depth estimation, and detection produce dense categorical fields,
continuous predictions, or variable sets of localized outputs. Test-time objectives for these outputs typically introduce task-specific prediction units~\cite{li2025adagpar},
confidence filters, geometric correspondences, or output representations \cite{tomar2023tesla}.
Such designs can suit a task. Their learning signals need adjustment to transfer across heterogeneous heads.
FATE preserves each native head and confines task-specific design to a fixed
readout of corresponding units. The cross-path relation, asymmetric KL
objective, and online protocol are shared across these output structures.

\endgroup
\noindent\textbf{Source-Prepared Test-Time Learning.}
Test-time training anticipates deployment-time updates during source training,
typically by coupling the downstream task with an auxiliary self-supervised
objective \cite{sun2020test, liu2021ttt++, gandelsman2022tmae} or by meta-learning the adaptation procedure \cite{bartler2022mt3, gu2025docttt}. These approaches make a
label-free signal available at deployment, but often require an additional head
or an objective outside the native task output. FATE instead uses the existing
downstream objective and head. Stochastic depth creates distinct computation
paths and downstream supervision prepares their task-output relation, which
remains measurable on unlabeled target inputs without an auxiliary source loss
or learned adaptation head.
Discrimination-aware channel pruning~\cite{ZhuangTZLGWHZ18} uses supervised losses to identify task-relevant channels for model compression.

\begin{figure*}[t]
    \centering
    \includegraphics[width=0.95\textwidth]{\fatesourcepath 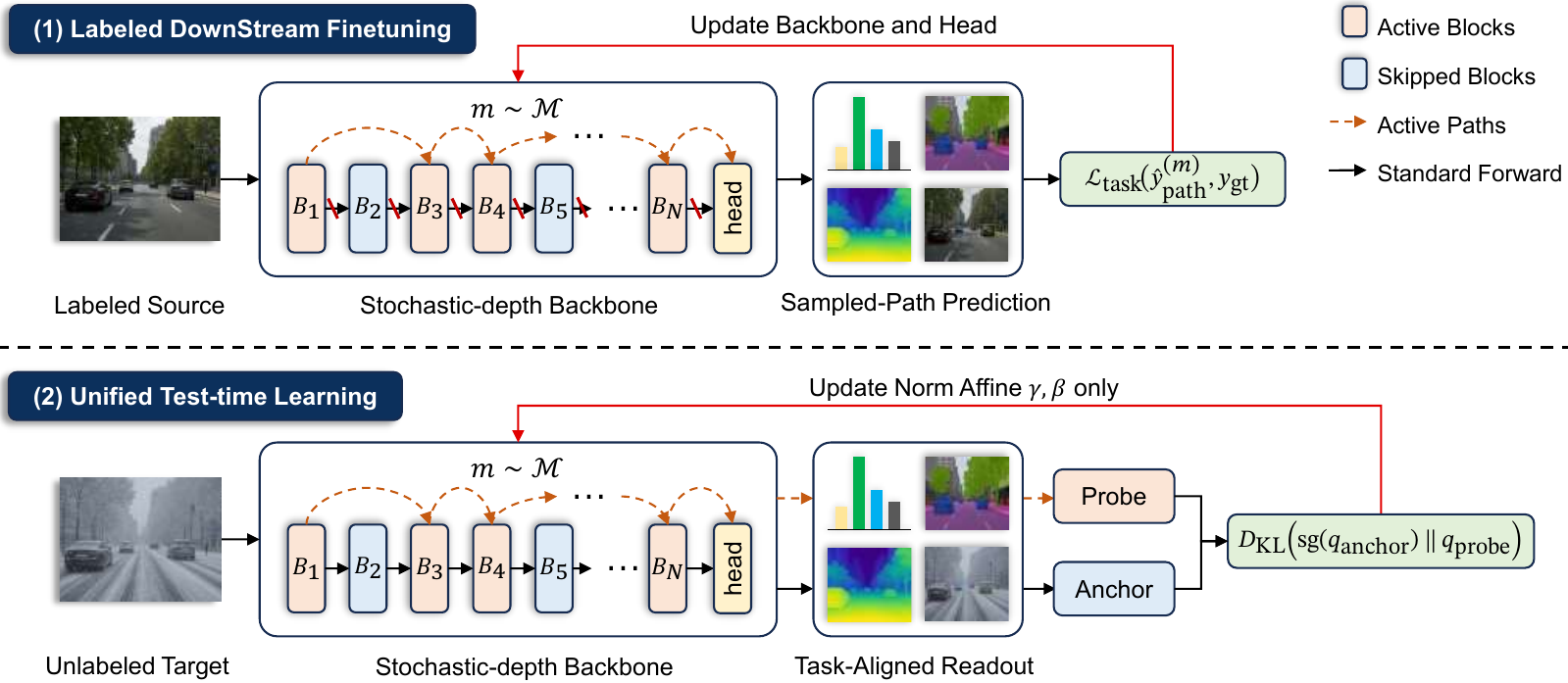}
    \caption{Overview of FATE's two stages. (1) During labeled downstream finetuning, stochastic-depth masks sample computation paths, and the ordinary task loss updates the backbone and head, preparing the paths with task supervision. (2) During source-free test-time learning, the deterministic full path produces the emitted prediction and detached anchor, while a sampled path produces the probe. A task-aligned, non-learned readout maps their native outputs to corresponding comparison distributions, and the anchor-to-probe KL updates only normalization affine parameters for future batches.}
    \label{fig:method}
\end{figure*}
\section{Problem Formulation}

Consider a downstream task \(\mathcal T\). Let \(F_{\theta}\) be a pretrained
VFM backbone and \(h_{\phi}^{\mathcal T}\) its task head. Their composition
\begin{equation}
g_{\Theta}^{\mathcal T}(x)
=h_{\phi}^{\mathcal T}\!\left(F_{\theta}(x)\right),
\qquad \Theta=(\theta,\phi),
\label{eq:task-model}
\end{equation}
defines the task model in its native output space. Before deployment, the model
is finetuned on labeled source data
\(\mathcal D_s=\{(x_i^s,y_i^s)\}\) using the task loss
\(\ell_{\mathcal T}\). Source inputs and labels are available during finetuning but \textit{become inaccessible post deployment} due to concerns such as privacy in practice.

The deployed model receives a stream of unlabeled data
\(\{B_t\}\), whose distribution may change over time. At step \(t\), the model performs both task prediction and adaptation
\begin{equation}
\hat z_t=g_{\Theta_t}^{\mathcal T}(B_t), \qquad \Theta_{t+1}=\mathcal A(\Theta_t,B_t).
\label{eq:online-prediction-adaptation}
\end{equation}
The adaptation rule \(\mathcal A\) may update a designated parameter subset
\(\Omega\subseteq\Theta\), but it cannot query target labels, which requires extra human annotations, or replay source data, which would introduce storage and privacy concerns.

\noindent\textbf{Unified Test-Time Learning.}
We seek a unified adaptation rule \(\mathcal A\) whose label-free objective and update protocol can be reused across heterogeneous VFM tasks. Existing TTA signals based on predictive entropy, confidence-selected pseudo-labels, or augmentation consistency depend on task-specific prediction units, probability models, confidence semantics, or invariance assumptions, which do not transfer directly among image-level class vectors, dense segmentation fields, continuous depth maps, and structured detection outputs. A unified test-time learning rule must operate across these outputs while preserving output structures and inducing update directions aligned with the target-task gradient. Designing such a rule remains an open challenge for VFMs.
\section{Methodology}

FATE uses labeled downstream finetuning to prepare a unified and task-aligned test-time learning signal for VFMs, enabling a common source-free adaptation rule across heterogeneous VFM tasks. Figure~\ref{fig:method} illustrates the two stages and their different update scopes, while Algorithm~\ref{alg:fate} summarizes the complete procedure of our FATE.

\begin{figure*}[!t]
    \centering
    \includegraphics[width=\textwidth]{\fatesourcepath 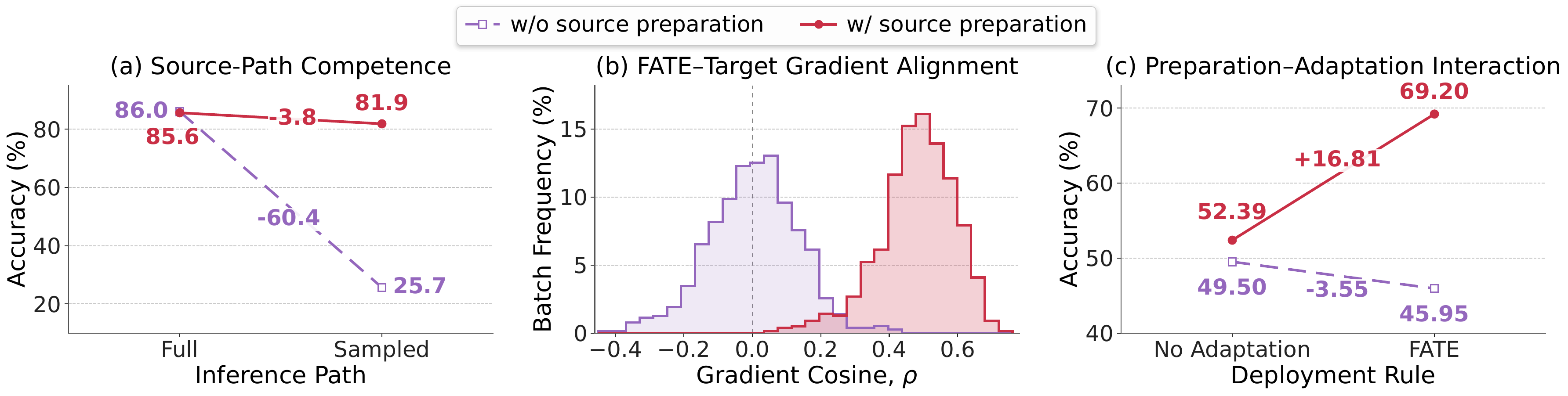}
    \caption{Controlled DINOv3-B/16 diagnostics with and without source preparation. (a) Full- and sampled-path task performance on the ImageNet validation set. (b) Fixed-checkpoint FATE–target gradient alignment over 782 severity-5 ImageNet-C Gaussian-noise batches, using one probe per batch and no target updates. (c) Stateful online adaptation, comparing NoAdapt and FATE over all 15 severity-5 ImageNet-C corruptions. Labels are used only for evaluation and offline gradient diagnosis.}
    \label{fig:stochastic-interfaces}
\end{figure*}

\subsection{Labeled Downstream Finetuning with Stochastic-Path Sampling}

At deployment, a useful test-time learning signal must be observable without labels while remaining relevant to the downstream task. FATE constructs this signal by comparing the deterministic full path with a stochastic-depth sampled path on the same input. By fixing the input and sharing the task head and model weights, FATE naturally yields \textit{a unified label-free learning rule across heterogeneous tasks: measure and minimize the prediction discrepancy between computation paths}. However, this rule is meaningful only if the sampled paths have learned the downstream task; otherwise, their discrepancy may reflect path failure rather than a differential response to target shift. FATE therefore uses labeled downstream finetuning to make the sampled paths—and hence the cross-path disagreement—task-relevant before deployment.

Let $F_{\theta}$ be a VFM backbone, $h_{\phi}$ the downstream task head, $m\sim\mathcal M$ a stochastic-depth mask~\cite{huang2016depth} applied on $F_{\theta}$, and $\Theta=(\theta,\phi)$. During labeled downstream finetuning, FATE keeps stochastic depth active: each forward pass samples $m$ and optimizes the resulting path with the ordinary downstream task loss. Relative to the corresponding deterministic finetuning recipe, the source data, task objective, and remaining optimization procedure are unchanged:
\begin{equation}
\begin{aligned}
\mathcal L_{\mathrm{src}}(\Theta)
&=\mathbb E_{(x,y)\sim\mathcal D_s}
  \mathbb E_{m\sim\mathcal M} \\
&\quad \ell_{\mathcal T}
  \left(h_{\phi}(F_{\theta}(x;m)),y\right).
\end{aligned}
\label{eq:source-preparation}
\end{equation}
One mask provides a Monte Carlo estimate of the inner expectation on each source forward pass. All parameters ordinarily trained during downstream finetuning, including the backbone and task head, remain trainable. Repeated mask sampling trains the path distribution with the same task supervision used for the deployed predictor. When the sampled paths and restored full path both attain low task loss, their common target constrains their disagreement while their distinct computations are preserved. This use of labeled finetuning prepares sampled paths as task-competent probes; deterministic source evaluation separately checks the competence of the restored full path on the source task.

\subsection{Unified Test-Time Learning via Anchor--Probe Adaptation}

FATE turns the task-relevant cross-path disagreement prepared during finetuning into a unified label-free update through anchor--probe adaptation.
At online step $t$, FATE first disables stochastic depth and computes the full-path anchor $z_t^a=g_{\Theta_t}^{\mathrm{full}}(B_t)=h_{\phi_t}(F_{\theta_t}(B_t;\mathbf 1))$. This prediction is emitted for evaluation before any update on $B_t$. FATE then samples $m_t\sim\mathcal M$ and computes the probe $z_t^p=g_{\Theta_t}^{\mathrm{probe}}(B_t;m_t)=h_{\phi_t}(F_{\theta_t}(B_t;m_t))$.

Each deployed head provides corresponding prediction units for the full and sampled paths: image-level units for classification, spatial units for dense prediction, and anchor-selected classification locations for detection. A fixed head-output mapping $\mathcal R_{\mathcal T}$ converts each pair into probability vectors:
\begin{equation}
\mathcal R_{\mathcal T}(z_t^a,z_t^p)
=\bigl\{(q_{t,u}^a,q_{t,u}^p)\bigr\}_{u\in\mathcal U_{\mathcal T}(z_t^a)}.
\label{eq:task-readout}
\end{equation}
The deployed head determines the unit indexing and probability representation. For brevity, write $\mathcal U_{\mathcal T}=\mathcal U_{\mathcal T}(z_t^a)$. Once the paired distributions are obtained, every task uses the same anchor-to-probe KL objective:
\begin{equation}
\mathcal L_{\mathrm{FATE}}(B_t)
=\frac{1}{|\mathcal U_{\mathcal T}|}
\sum_{u\in\mathcal U_{\mathcal T}}
D_{\mathrm{KL}}\!\left(
\operatorname{sg}(q_{t,u}^a)\,\|\,q_{t,u}^p
\right).
\label{eq:online-objective}
\end{equation}
The stop-gradient fixes the emitted full-path prediction as the target of the current update; gradients flow only through the probe into parameters that are reused by future full-path predictions. When the anchor is one-hot, Eq.~\eqref{eq:online-objective} reduces to probe cross-entropy, so hard segmentation is a special case of the same objective. If the mapping produces no valid units, FATE skips the update for that batch. Across tasks, FATE applies the same detached-anchor KL relation, update scope, and predict-then-update protocol; only the fixed head-output mapping follows the deployed head.

In our protocol, $\Omega\subset\Theta$ contains normalization scale and shift parameters and all remaining parameters are frozen. The online optimizer takes a step on Eq.~\eqref{eq:online-objective} and carries both model and optimizer state forward within a target stream. This update leaves the prediction already emitted for $B_t$ unchanged. The scored full-path forward is reused as the anchor, so each step requires one additional sampled-path forward. Deployment uses the current model and unlabeled batch, with no source replay or auxiliary model.

\begin{algorithm}[tb]
\small
\caption{\method{}: Source Preparation and Source-Free Test-Time Learning.}
\label{alg:fate}
\begin{algorithmic}[1]
\REQUIRE Source data $\mathcal D_s$, target stream $\{B_t\}$, model $g_\Theta$, task loss $\ell_{\mathcal T}$, masks $\mathcal M$, readout $\mathcal R_{\mathcal T}$, online parameters $\Omega$
\STATE \textbf{Source Preparation}
\FOR{each labeled source minibatch $(x_s,y_s)$}
    \STATE Sample $m\sim\mathcal M$; compute $z_s\leftarrow g_\Theta(x_s;m)$
    \STATE Update $\Theta$ using $\ell_{\mathcal T}(z_s,y_s)$
\ENDFOR
\STATE Set $\Theta_1\leftarrow\Theta$; restore the full path; freeze $\Theta_1\setminus\Omega$
\STATE \textbf{Source-Free Test-Time Learning}
\FOR{each unlabeled target batch $B_t$}
    \STATE Compute and emit $z_t^a\leftarrow g_{\Theta_t}^{\mathrm{full}}(B_t)$
    \STATE Sample $m_t\sim\mathcal M$; compute $z_t^p\leftarrow g_{\Theta_t}^{\mathrm{probe}}(B_t;m_t)$
    \STATE Compute $\{(q_{t,u}^a,q_{t,u}^p)\}_{u\in\mathcal U_t}\leftarrow\mathcal R_{\mathcal T}(z_t^a,z_t^p)$
    \STATE If $\mathcal U_t\neq\varnothing$, update $\Omega_t$ using Eq.~\eqref{eq:online-objective}
\ENDFOR
\ENSURE Pre-update full-path predictions $\{z_t^a\}$
\end{algorithmic}
\end{algorithm}

\subsection{How Source Preparation Controls the Pre-Existing Component of the FATE Update}
\label{sec:why-source-preparation}

For analysis only, let \(g_T\) and \(g_F\) denote the supervised target and
FATE gradients. Since \(-g_T\) is the ideal target descent direction, alignment
requires \(\langle g_T,g_F\rangle>0\). Stochastic path sampling makes \(g_F\)
random, so we study the expected FATE--target gradient alignment
\(\langle g_T,\mathbb E[g_F]\rangle>0\) and ask how source preparation
controls the component of \(g_F\) induced by pre-deployment path mismatch.

\paragraph{FATE gradient and decomposition.}
For target input \(\tilde x\), let \(q^a(\tilde x)\) and \(q_m^p(\tilde x)\)
be the full- and sampled-path categorical predictions, and let
\(J_m^p(\tilde x):=\partial z_m^p(\tilde x)/\partial\Omega\) be the sampled-path
logit Jacobian. The detached-anchor KL yields
\begin{equation}
g_F(\tilde x,m)
={J_m^p(\tilde x)}^\top
\left[q_m^p(\tilde x)-q^a(\tilde x)\right].
\label{eq:fate-categorical-gradient}
\end{equation}

Let \(T\) map source input \(x\) to a label-preserving test counterpart \(Tx\),
with the same path \(m\) for both. Define the source path mismatch
\(b_m(x):=q_m^p(x)-q^a(x)\) and the differential shift response
\(\Delta_m^T(x):=[q_m^p(Tx)-q_m^p(x)]-[q^a(Tx)-q^a(x)]\). With
\(J:=J_m^p(Tx)\), let \(g_{\mathrm{pre}}:=J^\top b_m(x)\) be the pre-existing
mismatch component and
\(g_{\mathrm{shift}}:=J^\top\Delta_m^T(x)\) the differential-response
component. Then
\begin{equation}
g_F=g_{\mathrm{pre}}+g_{\mathrm{shift}}.
\label{eq:target-residual-decomposition}
\end{equation}

Linearity and Cauchy--Schwarz give
\begin{equation}
\left\langle g_T,\mathbb E[g_F]\right\rangle
\geq
\left\langle g_T,\mathbb E[g_{\mathrm{shift}}]\right\rangle
-\lVert g_T\rVert_2
\lVert\mathbb E[g_{\mathrm{pre}}]\rVert_2.
\label{eq:alignment-worst-case}
\end{equation}
Thus \(\lVert\mathbb E[g_{\mathrm{pre}}]\rVert_2\) measures the pre-existing
mismatch component in the bound. The following theorem bounds this component
in terms of source risks.

\begin{samepage}
\begin{theorem}[Pre-Existing Mismatch Bound]
\label{thm:source-prepared-alignment}
At a fixed checkpoint, let \(\pi_y\) denote the supervised source-label
distribution (including label smoothing) and define
\[
R_a^s:=\mathbb E D_{\mathrm{KL}}(\pi_y\|q^a(x)),
\qquad
R_p^s:=\mathbb E D_{\mathrm{KL}}(\pi_y\|q_m^p(x)).
\]
Assume that \(x\) and \(Tx\) use the same \(m\) and
\(\lVert{J_m^p(Tx)}^\top\rVert_{1\rightarrow2}\leq C\) almost surely. Then
\begin{equation}
\lVert\mathbb E[g_{\mathrm{pre}}]\rVert_2
\leq\epsilon,\qquad
\epsilon:=C\!\left(\sqrt{2R_a^s}+\sqrt{2R_p^s}\right).
\label{eq:source-prepared-alignment}
\end{equation}
\end{theorem}

\noindent\textit{Proof.} See Appendix~\ref{app:proofs}.
\end{samepage}

\paragraph{Implication.}
Source preparation limits the FATE gradient component caused by path mismatch that already exists before deployment. Specifically, stochastic-path finetuning reduces \(R_p^s\), while the restored full-path risk \(R_a^s\) is measured separately; lower values shrink \(\epsilon\) in Eq.~\eqref{eq:source-prepared-alignment}, tightening control of this pre-existing component. Figure~\ref{fig:stochastic-interfaces} (a) supports this effect: sampled-path accuracy rises from 25.7\% to 81.9\%, while full-path accuracy changes from 86.0\% to 85.6\%.
Panel (b) then examines whether the resulting FATE gradient points in a direction compatible with the supervised target-task gradient. At fixed checkpoints, their mean cosine rises from 0.004 without preparation to 0.480 with preparation, while panel (c) further shows the corresponding improvement from -3.55 to +16.81 points under stateful online adaptation.

\begin{table*}[t]
\centering
\footnotesize
\setlength{\tabcolsep}{0pt}
\begin{tabularx}{\textwidth}{@{}l@{\hspace{3pt}}l*{3}{Y}*{3}{Y}*{3}{Y}*{3}{Y}c@{}}
\toprule
& Method & \multicolumn{3}{c}{DINOv3} & \multicolumn{3}{c}{DINOv2} & \multicolumn{3}{c}{BEiT} & \multicolumn{3}{c}{iBOT} & Mean \\
\cmidrule(lr){3-5}\cmidrule(lr){6-8}\cmidrule(lr){9-11}\cmidrule(lr){12-14}
\midrule
\textit{Cls. $\uparrow$} & \textit{Target} & IN-C & IN-R & IN-A & IN-C & IN-R & IN-A & IN-C & IN-R & IN-A & IN-C & IN-R & IN-A & \\
& No adapt & 52.39 & 56.76 & 38.79 & 48.81 & 47.22 & 33.93 & 48.05 & 42.14 & 24.75 & 39.86 & 33.43 & 15.56 & 40.14 \\
& Tent & 62.63 & 39.12 & \underline{46.95} & 48.05 & 17.83 & 34.48 & 53.01 & 5.17 & 30.13 & 40.87 & 7.84 & \textbf{21.47} & 33.96 \\
& EATA & 69.14 & \underline{66.48} & 44.59 & 34.92 & \underline{49.39} & 26.35 & \underline{64.48} & 49.30 & 12.60 & \underline{59.33} & \underline{41.30} & 18.52 & 44.70 \\
& SAR & \underline{69.19} & 63.80 & 46.71 & 56.97 & 31.37 & \underline{41.11} & 63.80 & 42.78 & 29.55 & 56.23 & 27.98 & \underline{20.49} & \underline{45.83} \\
& SPA & 63.57 & 61.62 & 41.63 & \underline{57.16} & 49.00 & 26.31 & 63.37 & \underline{53.12} & \underline{30.17} & 52.40 & 36.60 & 14.99 & 45.83 \\
& \method{} (Ours) & \textbf{69.20} & \textbf{71.06} & \textbf{49.56} & \textbf{66.26} & \textbf{60.68} & \textbf{43.33} & \textbf{67.22} & \textbf{58.97} & \textbf{34.35} & \textbf{59.56} & \textbf{42.15} & 19.63 & \textbf{53.50} \\
\midrule
\textit{Seg. $\uparrow$} & \textit{Target} & ACDC & City-C & WD2 & ACDC & City-C & WD2 & ACDC & City-C & WD2 & ACDC & City-C & WD2 & \\
& No adapt & 62.20 & 52.18 & 54.63 & 47.03 & 38.82 & 42.43 & 52.66 & 41.95 & 50.84 & 47.32 & 36.06 & 38.87 & 47.08 \\
& Tent & 63.12 & 52.19 & 56.53 & 46.81 & 37.56 & 43.24 & 50.13 & 41.01 & 48.47 & 47.45 & 34.81 & 41.20 & 46.88 \\
& EATA & 62.20 & 52.23 & 54.63 & 47.08 & 39.22 & 42.53 & 52.66 & 41.95 & 50.84 & 47.32 & 36.06 & 38.87 & 47.13 \\
& SAR & 63.04 & 53.57 & \underline{56.65} & 36.83 & 32.19 & \underline{44.06} & 42.35 & 38.23 & 45.35 & 47.42 & 35.24 & 41.91 & 44.74 \\
& SPA & \textbf{63.76} & 53.35 & 56.56 & \underline{49.48} & \textbf{40.65} & 39.27 & 44.71 & 41.85 & 41.30 & 48.50 & 37.46 & 38.40 & 46.27 \\
& Hybrid-TTA & 61.21 & \underline{57.68} & 52.54 & 48.68 & 37.27 & 30.13 & \textbf{60.11} & \textbf{46.34} & \textbf{53.92} & \textbf{53.41} & \textbf{40.26} & \textbf{45.85} & \underline{48.95} \\
& \method{} (Ours) & \underline{63.65} & \textbf{60.10} & \textbf{58.28} & \textbf{51.76} & \underline{40.30} & \textbf{45.96} & \underline{57.79} & \underline{45.64} & \underline{53.40} & \underline{51.02} & \underline{38.43} & \underline{42.99} & \textbf{50.78} \\
\midrule
\textit{Dep $\downarrow$} & \textit{Target} & \multicolumn{3}{c}{NYU-C / KITTI-C} & \multicolumn{3}{c}{NYU-C / KITTI-C} & \multicolumn{3}{c}{NYU-C / KITTI-C} & \multicolumn{3}{c}{NYU-C / KITTI-C} & \\
& NoAd. & \multicolumn{3}{c}{\depthpair{0.1882}{0.1439}} & \multicolumn{3}{c}{\depthpair{0.2226}{0.1960}} & \multicolumn{3}{c}{\depthpair{0.2202}{0.2433}} & \multicolumn{3}{c}{\depthpair{0.2697}{0.2471}} & 0.2164 \\
& Tent & \multicolumn{3}{c}{\depthpair{0.1879}{0.1440}} & \multicolumn{3}{c}{\depthpair{0.2226}{0.1961}} & \multicolumn{3}{c}{\depthpair{0.2374}{0.2438}} & \multicolumn{3}{c}{\depthpair{0.2697}{0.2472}} & 0.2186 \\
& EATA & \multicolumn{3}{c}{\depthpair{0.1879}{0.1439}} & \multicolumn{3}{c}{\depthpair{0.2226}{0.1961}} & \multicolumn{3}{c}{\depthpair{0.2214}{0.2434}} & \multicolumn{3}{c}{\depthpair{0.2697}{0.2471}} & 0.2165 \\
& SAR & \multicolumn{3}{c}{\depthpair{0.1879}{0.1440}} & \multicolumn{3}{c}{\depthpair{0.2226}{0.1961}} & \multicolumn{3}{c}{\depthpair{0.2327}{0.2437}} & \multicolumn{3}{c}{\depthpair{0.2697}{0.2472}} & 0.2180 \\
& SPA & \multicolumn{3}{c}{\depthpair{0.1881}{0.1439}} & \multicolumn{3}{c}{\depthpair{0.2226}{0.1960}} & \multicolumn{3}{c}{\depthpair{0.2202}{0.2433}} & \multicolumn{3}{c}{\depthpair{0.2694}{0.2478}} & 0.2164 \\
& MIC & \multicolumn{3}{c}{\depthpair{\underline{0.1849}}{\underline{0.1397}}} & \multicolumn{3}{c}{\depthpair{\underline{0.2206}}{\underline{0.1854}}} & \multicolumn{3}{c}{\depthpair{\underline{0.2195}}{\underline{0.2280}}} & \multicolumn{3}{c}{\depthpair{\underline{0.2680}}{\underline{0.2426}}} & \underline{0.2111} \\
& \method{} (Ours) & \multicolumn{3}{c}{\depthpair{\textbf{0.1815}}{\textbf{0.1299}}} & \multicolumn{3}{c}{\depthpair{\textbf{0.2154}}{\textbf{0.1499}}} & \multicolumn{3}{c}{\depthpair{\textbf{0.2189}}{\textbf{0.2167}}} & \multicolumn{3}{c}{\depthpair{\textbf{0.2483}}{\textbf{0.2051}}} & \textbf{0.1957} \\
\midrule
\textit{Det. $\uparrow$} & \textit{Target} & C-C & C-O & P-C & C-C & C-O & P-C & C-C & C-O & P-C & C-C & C-O & P-C & \\
& No adapt & 24.40 & 40.15 & 39.78 & 16.62 & 22.33 & 26.12 & 19.95 & 26.39 & 34.71 & 15.24 & 20.89 & 23.56 & 25.85 \\
& Tent & 24.40 & 40.15 & 39.78 & 16.59 & 22.32 & 26.05 & 19.94 & 26.39 & 34.67 & 15.22 & 20.87 & 23.51 & 25.82 \\
& EATA & 24.41 & 40.13 & 39.80 & 16.55 & 22.36 & 25.94 & 19.95 & 26.39 & 34.69 & 15.00 & 20.90 & 23.14 & 25.77 \\
& SAR & 24.40 & 40.15 & 39.78 & 16.62 & 22.33 & 26.12 & 19.95 & 26.39 & 34.71 & 15.24 & 20.89 & 23.56 & 25.85 \\
& SPA & 25.82 & \underline{40.49} & 41.64 & 16.65 & 22.38 & 25.69 & 20.14 & 26.50 & 35.05 & 15.31 & 20.85 & 23.13 & 26.14 \\
& WHW & \underline{27.14} & 37.47 & 39.66 & \underline{20.82} & \textbf{24.33} & \underline{32.45} & \underline{22.81} & \underline{27.76} & 38.28 & \underline{18.19} & \underline{21.68} & \underline{28.62} & \underline{28.27} \\
& \method{} (Ours) & 26.56 & \textbf{40.83} & \textbf{44.16} & 17.09 & 22.48 & 26.30 & 21.46 & 26.38 & \underline{38.77} & 15.59 & 20.91 & 23.60 & 27.01 \\
& \method{}+WHW & \textbf{27.36} & 39.55 & \underline{42.10} & \textbf{21.07} & \underline{23.96} & \textbf{33.49} & \textbf{23.00} & \textbf{27.95} & \textbf{39.05} & \textbf{18.44} & \textbf{22.54} & \textbf{29.24} & \textbf{28.98} \\
\bottomrule
\end{tabularx}
\caption{Comparisons with general and task-specific TTA methods across four tasks and VFM backbones. Metrics are top-1 accuracy (\%), mIoU (\%), AbsRel, and AP. Bold and underlining denote the best and second-best results; Mean averages all backbone--target settings per task.}
\label{tab:main-results}
\end{table*}
\section{Experiments}

\subsection{Experimental Setup}

\noindent\textbf{Tasks and models.}
We study classification, semantic segmentation, monocular depth, and object detection with DINOv3-B/16, DINOv2-B/14, BEiT-B/16, and iBOT-B/16.
The respective source datasets are ImageNet-1K, Cityscapes, NYUv2/KITTI Eigen, and COCO2017 \cite{deng2009imagenet, cordts2016cityscapes, silberman2012indoor, eigen2014depth, lin2014microsoft}.
Their targets are ImageNet-C, ImageNet-R, and ImageNet-A \cite{hendrycks2019benchmarking, hendrycks2021many, hendrycks2021natural}; ACDC, Cityscapes-C (City-C), and WildDash2 (WD2) \cite{SDV21acdc, kamann2021benchmarking, zendel2022unifying}; NYU-C and KITTI-C \cite{kong2023robodepth}; and COCO-C (C-C), Pascal-C (P-C) \cite{michaelis2019benchmarking}, and COCO-O (C-O) \cite{mao2023coco}.
Corruption benchmarks use all corruption types at severity level 5; metrics are top-1 accuracy, mIoU, AbsRel, and AP. NYU-C represents indoor depth and KITTI-C outdoor driving, providing complementary indoor and outdoor evaluations for depth adaptation.

\noindent\textbf{Baselines and implementation details.}
All tasks include NoAdapt, Tent, EATA, SAR, SPA, and FATE.
Task-specific comparisons include Hybrid-TTA \cite{park2024hybrid} for segmentation, MIC \cite{sojka2025adaptive} for depth, and WHW \cite{yoo2024and} for detection.
Within each task--backbone setting in Table~\ref{tab:main-results}, methods share the source checkpoint, task head, preprocessing, target stream, and evaluator.
FATE performs predict-then-update with one sampled probe per update and optimizes normalization affine parameters.
Stochastic depth is set to $0.1$ in both stages; batch sizes are 64 for classification and 1 for dense prediction and detection.
Appendix~\ref{app:implementation} details offline learning-rate selection and transfer across target benchmarks. Appendix~\ref{app:detailed-results} reports per-domain results.

\subsection{Main Results}

Table~\ref{tab:main-results} compares FATE with applicable baselines across four tasks, four VFMs, and diverse target benchmarks. Appendix~\ref{app:additional} examines learning-rate selection, a second depth decoder, and the update scope of Hybrid-TTA.

\noindent\textbf{Classification.}
FATE leads eleven of twelve classification settings and averages 53.50\%, 7.67 points above the best baseline.
Its gains span corruption, rendition, and adversarial shifts, although iBOT ImageNet-A remains the single exception, where Tent performs better.

\noindent\textbf{Semantic segmentation.}
FATE attains the best mean mIoU of 50.78\% but leads only four individual settings; Hybrid-TTA reaches 48.95\% and performs better on the BEiT and iBOT targets.
The shared output-level objective therefore transfers broadly, while a segmentation-specific adapter remains preferable for particular backbone--target pairs.

\noindent\textbf{Monocular depth.}
FATE attains the lowest AbsRel in all eight settings and averages 0.1957 versus MIC's 0.2111.
The reductions are largest on outdoor KITTI-C for DINOv2 and iBOT, whereas BEiT's indoor gain is small.
The depth benefit is consistent in direction, while its magnitude varies with environment and prepared representation across backbones.

\noindent\textbf{Object detection.}
Standalone FATE improves mean AP from 25.85 to 27.01 and is particularly effective with DINOv3, but WHW is stronger overall at 28.27.
Combining FATE's output-level and WHW's feature-level alignment signals yields 28.98 AP and leads nine of twelve settings, improving WHW by 0.71 and FATE by 1.97 points.
The complementary gains show that FATE can augment a detector-specific update rule when feature alignment alone does not transfer uniformly across backbones.

\subsection{Further Analysis and Ablations}
\label{sec:analysis}

We use DINOv3-B/16 to analyze challenging streams, source preparation, and adaptation design.

\begin{table}[htbp]
\centering
\footnotesize
\setlength{\tabcolsep}{2.5pt}
\begin{tabular}{lccccc}
\toprule
Stream & NoAd. & Tent & EATA & SAR & \method{} \\
\midrule
Label shift  & 52.39 & 54.94 & 45.35 & \textbf{67.49} & 67.14 \\
Mixed shifts & 52.39 & 31.90 & 64.81 & 64.20 & \textbf{65.03} \\
Continual    & 52.39 & 2.05 & \textbf{69.02} & 67.36 & 68.61 \\
Batch size 1 & 52.39 & 63.75 & 66.30 & 66.88 & \textbf{69.38} \\
\bottomrule
\end{tabular}
\caption{Comparisons under challenging ImageNet-C streams w.r.t. top-1 accuracy (\%). NoAdapt uses the shared static-model reference; mixed shifts interleave all 15 severity-5 corruptions, while continual presents them as fixed domain blocks without resetting the model.}
\label{tab:challenging-streams}
\end{table}

\begin{table}[htbp]
\centering
\footnotesize
\setlength{\tabcolsep}{2.5pt}
\begin{tabular}{lcccccc}
\toprule
SD in FT & NoAd. & Tent & EATA & SAR & SPA & \method{} \\
\midrule
Off & 49.46 & 36.45 & 59.91 & 54.67 & 60.16 & 47.87 \\
On  & 49.31 & 49.57 & 60.07 & 59.90 & 55.61 & \textbf{63.27} \\
\bottomrule
\end{tabular}
\caption{Effect of stochastic depth during labeled finetuning on mean top-1 accuracy (\%) over ImageNet-C/R/A. Results use DINOv3-B/16 with all online settings fixed.}
\label{tab:source-preparation-control}
\end{table}

\begin{figure*}[t]
\centering
\includegraphics[width=0.87\textwidth]{\fatesourcepath 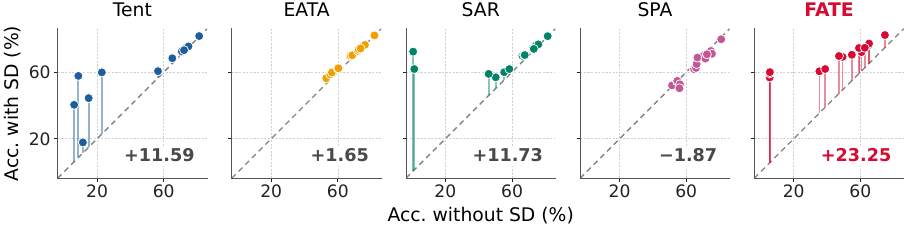}
\caption{Effect of stochastic depth (SD) during finetuning on ImageNet-C with DINOv3-B/16. Each point pairs top-1 accuracies for one corruption at severity 5. Points above the diagonal indicate higher accuracy with SD. Each panel reports the mean change in accuracy across all 15 corruptions (SD on minus SD off).}
\label{fig:sd-corruptions}
\end{figure*}

\paragraph{Challenging Streams.}
Beyond per-corruption evaluation, we test class-imbalanced label shift~\cite{li2025robustshift}, an interleaved corruption mixture, a continual domain-block stream, and batch-size-one adaptation.

FATE leads under mixed shifts and batch size one with 65.03\% and 69.38\%, and is within 0.35 points of SAR under label shift. In the continual domain-block stream, EATA leads with 69.02\%, followed closely by FATE at 68.61\%; SAR reaches 67.36\%, while unfiltered entropy minimization causes Tent to collapse to 2.05\%. FATE therefore remains robust when updates carry across domain boundaries, and its batch-one result is consistent with an adaptation signal formed within each image rather than across the batch.

\begin{table*}[t]
\centering

\begin{minipage}[t]{0.28\textwidth}
\vspace{0pt}
\centering
{\footnotesize
\setlength{\tabcolsep}{2pt}
\begin{tabular}{@{}lc@{}}
\toprule
Update scope & Top-1 (\%) \\
\midrule
Head only & 54.76 \\
Head + norm. & 60.92 \\
Backbone + head & \textbf{69.20} \\
\bottomrule
\end{tabular}
}
\captionof{table}{Effect of update scope in source preparation. We report top-1 acc on ImageNet-C with DINOv3.}
\label{tab:source-update-scope}
\end{minipage}
\hfill
\begin{minipage}[t]{0.41\textwidth}
\vspace{0pt}
\centering
{\footnotesize
\setlength{\tabcolsep}{1.8pt}
\begin{tabular}{@{}lcccc@{}}
\toprule
Anchor $\rightarrow$ probe
& SG
& IN-C $\uparrow$
& NYU-C $\downarrow$
& C-O $\uparrow$ \\
\midrule
Full $\rightarrow$ stoch.
& Yes
& \textbf{69.20}
& \textbf{0.1815}
& \textbf{40.83} \\
Stoch. $\rightarrow$ stoch.
& Yes
& 12.22
& 0.2029
& 40.10 \\
Full $\rightarrow$ stoch.
& No
& 7.66
& 0.2016
& 39.64 \\
\bottomrule
\end{tabular}
}
\captionof{table}{Anchor--probe design on ImageNet-C (IN-C, top-1 accuracy), NYU-C (AbsRel), and COCO-O (C-O, AP). SG denotes stop-gradient.}
\label{tab:planned-interface-ablation}
\end{minipage}
\hfill
\begin{minipage}[t]{0.28\textwidth}
\vspace{0pt}
\centering
{\footnotesize
\setlength{\tabcolsep}{2pt}
\begin{tabular}{@{}lccc@{}}
\toprule
Probe rate & 0.05 & 0.10 & 0.20 \\
\midrule
Unprepared FATE
& 50.10
& 45.95
& 21.02 \\
Prepared FATE
& 69.07
& \textbf{69.20}
& 64.38 \\
\bottomrule
\end{tabular}
}
\captionof{table}{Effect of different runtime stochastic-depth rates. We report top-1 accuracy on ImageNet-C with DINOv3.}
\label{tab:planned-sd-rate}
\end{minipage}
\vspace{-9pt}
\end{table*}

\begin{table*}[t]
\centering
\footnotesize
\setlength{\tabcolsep}{3pt}
\begin{tabular*}{0.9\textwidth}{@{\extracolsep{\fill}}lllclr@{}}
\toprule
Method & Starting point & Source objective & Epochs & Online objective & Top-1 (\%) \\
\midrule
\faterows{source-comparison}
\bottomrule
\end{tabular*}
\captionsetup{skip=5pt,justification=justified,singlelinecheck=false}
\caption{Mean top-1 accuracy across 15 ImageNet-C corruptions at severity 5 (DINOv3-B/16). Epoch counts exclude the ten epochs of labeled finetuning for the SD-on and SD-off classifiers.}
\label{tab:source-prepared-baselines}
\end{table*}

\paragraph{Source Preparation.}
Table~\ref{tab:source-preparation-control} varies only the labeled-finetuning checkpoint. Path sampling raises FATE from 47.87\% to 63.27\%. Tent and SAR gain 13.12 and 5.23 points, while SPA drops 4.55 points. Comparable clean source accuracies (86.22\% without sampling, 85.73\% with it) isolate the effect of path preparation from checkpoint quality.
Figure~\ref{fig:sd-corruptions} breaks down the ImageNet-C results by corruption. Enabling SD improves FATE on all 15 corruptions, with increases above ten points on 14. The largest changes occur for Gaussian, shot, and impulse noise, where accuracy rises from below 6\% to above 56\% in each case.

\noindent\begin{minipage}[t]{0.46\columnwidth}
\setlength{\rightskip}{0pt plus 6pt}
\hyphenpenalty=500
\textbf{Preparing an Existing\newline Classifier.}\hspace{0.6em}
Can a classifier finetuned with SD disabled still benefit from FATE? We keep a frozen copy as the teacher and train the student with SD enabled to match the teacher's class probabilities. Self-distillation on 64 source images per class raises ImageNet-C accuracy from 45.95\% to 61.00\% (\mbox{Figure~\ref{fig:distillation}}).
\end{minipage}\hfill
\begin{minipage}[t]{0.50\columnwidth}
\vspace{-7pt}
\centering
\includegraphics[width=\linewidth]{\fatesourcepath 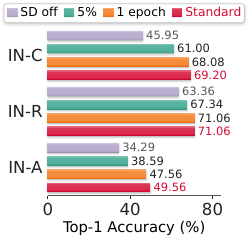}
\captionsetup{skip=3pt,font=small,justification=justified,singlelinecheck=false}
\captionof{figure}{FATE accuracy across four source preparation settings.}
\label{fig:distillation}
\end{minipage}\par
\noindent The student sees each of these 64,000 images once. After 500 updates on 5\% of ImageNet-1K, the gap to standard FATE on ImageNet-C falls from 23.25 to 8.20 points. One full epoch of self-distillation yields 68.08\%, versus 69.20\% with SD during labeled finetuning (Standard). The gap stays below two points on each of the 15 corruptions. With 5\% of the source data, accuracy rises from 63.36\% to 67.34\% on ImageNet-R and from 34.29\% to 38.59\% on ImageNet-A. After one full epoch, the student matches standard FATE at 71.06\% on ImageNet-R and reaches 47.56\% on \mbox{ImageNet-A}. Appendix~\ref{app:distill} compares soft targets with hard targets and ground-truth labels on ImageNet-C.

\paragraph{Source Update Scope.}
Updating the full backbone and task head during source preparation yields 69.20\%, compared with 60.92\% for head plus normalization and 54.76\% for the head alone (Table~\ref{tab:source-update-scope}). The 14.44-point gap over head-only preparation indicates that exposing only the classifier to sampled paths is insufficient; the backbone must also learn task-relevant sampled representations. This separates broad source preparation from the lightweight normalization-only update applied during deployment.

\noindent\begin{minipage}[t]{0.46\columnwidth}
\setlength{\rightskip}{0pt plus 6pt}
\hyphenpenalty=500
\textbf{Online Adaptation\newline on ImageNet-R.}\hspace{0.6em}
All five methods use the same DINOv3-B/16 checkpoint and image order. FATE leads at all seven points in \mbox{Figure~\ref{fig:imagenet-r-stream}}. After the first 5,120 images, cumulative accuracy reaches 64.88\% for FATE and 62.66\% for SAR, its closest competitor.
\end{minipage}\hfill
\begin{minipage}[t]{0.50\columnwidth}
\vspace{-7pt}
\centering
\includegraphics[width=\linewidth]{\fatesourcepath 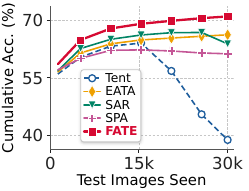}
\captionsetup{skip=3pt,font=small,justification=justified,singlelinecheck=false}
\captionof{figure}{Cumulative top-1 accuracy on ImageNet-R.}
\label{fig:imagenet-r-stream}
\end{minipage}\par
\noindent After 30,000 images, FATE reaches 71.00\% and EATA ranks second at 66.22\%.

\paragraph{Anchor--Probe Roles.}
The full-path detached anchor gives 69.20\% on ImageNet-C, while a stochastic anchor and removal of stop-gradient reduce accuracy to 12.22\% and 7.66\% (Table~\ref{tab:planned-interface-ablation}). These drops show that stochastic disagreement alone is insufficient: the deterministic path must define the target and gradients must be routed asymmetrically. The same ordering holds on NYU-C and COCO-O, where the canonical design reaches 0.1815 AbsRel and 40.83 AP, respectively.

\paragraph{Probe Rate.}
We use a stochastic-depth rate of 0.1 during source preparation and online probing.
Table~\ref{tab:planned-sd-rate} varies the online rate for prepared and unprepared checkpoints. Prepared FATE is stable at 0.05 and 0.10 but declines at 0.20; without preparation, accuracy drops as the rate increases. We retain 0.10 to match source preparation.
Reducing the probe rate to 0.05 leaves a substantial gap between the two checkpoints.

\begin{table*}[t]
\centering
\footnotesize
\setlength{\tabcolsep}{3pt}
\begin{tabular*}{0.9\textwidth}{@{\extracolsep{\fill}}lrrrrrrrrr@{}}
\toprule
& \multicolumn{3}{c}{Classification ($B{=}64$)} & \multicolumn{2}{c}{Segmentation} & \multicolumn{2}{c}{Depth} & \multicolumn{2}{c}{Detection} \\
\cmidrule(lr){2-4}\cmidrule(lr){5-6}\cmidrule(lr){7-8}\cmidrule(l){9-10}
Method & ms & GiB & Trainable params & ms & GiB & ms & GiB & ms & GiB \\
\midrule
\faterows{online-efficiency}
\bottomrule
\end{tabular*}
\captionsetup{skip=5pt,justification=justified,singlelinecheck=false}
\caption{Mean batch latency and peak allocated memory on a 40\,GB A100. Batch size $B$ is 1 unless specified. $^{*}$\,Fallback variant. $^{\dagger}$\,Four optimizer steps over 60 timed images (Appendix~\ref{app:timing}).}
\label{tab:adaptation-overhead}
\end{table*}

\paragraph{Source-Prepared TTA.}
Table~\ref{tab:source-prepared-baselines} compares methods that prepare a test-time signal before deployment. FATE reaches 69.20\%, versus 66.76\% for TTT++ and 59.76\% for TTT, averaged over all 15 severity-5 corruptions. FATE uses the native task objective for source preparation and compares predictions from the existing task head during deployment.
When initialized from the same SD-on classifier as FATE and trained for ten more epochs with their respective auxiliary tasks, TTT and TTT++ reach 59.43\% and 66.97\%.

\paragraph{Efficiency.}
Table~\ref{tab:adaptation-overhead} reports online costs across four tasks on a single 40\,GB A100 GPU. For classification, we measure DINOv3-B/16 on ImageNet-R at batch size 64. FATE takes 497.5\,ms per batch. Its peak memory of 6.39\,GiB is close to that of Tent (6.36\,GiB) and EATA (6.35\,GiB).
FATE's extra sampled-path pass remains cheaper than SAR's two-step update and SPA's multi-branch adaptation. FATE, Tent, EATA, and SAR each adapt 38.4K parameters.
FATE has lower latency and peak memory than SPA on all four tasks. On NYU-C contrast, FATE takes 76.4\,ms per image and MIC takes 122.8\,ms. On~ACDC~fog,~FATE takes 3.8\% longer per image than Hybrid-TTA but uses about half the peak memory (2.95 vs.\ 5.70\,GiB).

\begin{table}[htbp]
\centering
\footnotesize
\setlength{\tabcolsep}{2pt}
\begin{tabular}{lcccc}
\toprule
Metric / seed & 2021 & 2022 & 2023 & Mean $\pm$ std. \\
\midrule
IN-R Top-1 $\uparrow$ & 71.00 & 71.01 & 71.18 & $71.06 \pm 0.10$ \\
WD2 mIoU $\uparrow$ & 58.28 & 58.75 & 58.17 & $58.40 \pm 0.31$ \\
NYU-C AbsRel $\downarrow$ & 0.1815 & 0.1822 & 0.1823 & $0.1820 \pm 0.0004$ \\
C-O AP $\uparrow$ & 40.69 & 41.00 & 40.89 & $40.86 \pm 0.16$ \\
\bottomrule
\end{tabular}
\captionsetup{skip=5pt}
\caption{FATE stability across runtime path seeds on ImageNet-R, WildDash2, NYU-C, and COCO-O. Target order is fixed and metrics follow each row.}
\label{tab:path-seed-stability}
\end{table}

\paragraph{Seed Stability.}
Figure~\ref{fig:imagenet-r-stream} shows the run with path seed 2021. With target order fixed, FATE has standard deviations of 0.10 points on ImageNet-R, 0.31 points on WildDash2, $4.0{\times}10^{-4}$ AbsRel on NYU-C, and 0.16 AP on COCO-O (Table~\ref{tab:path-seed-stability}). The small variation across all four tasks is below the corresponding cross-method margins in Table~\ref{tab:main-results}.


\section{Conclusion}

We introduced FATE, which extends the task generality of VFMs to test-time learning by using labeled downstream finetuning to prepare a unified and task-aligned signal for subsequent test-time adaptation. Source supervision prepares sampled stochastic-depth paths, while the full-path anchor, sampled-path probe, and fixed task readouts instantiate a common anchor-to-probe KL update across heterogeneous native outputs. Our analysis shows that source preparation controls the gradient component induced by pre-existing path mismatch and that positive alignment between the FATE gradient and the supervised target-task gradient enables local target improvement at a suitable step size. 
Experiments across four VFMs, four downstream tasks, and 106 domain shifts demonstrate the broad effectiveness of this interface, showing that downstream finetuning can prepare VFMs not only for diverse task predictions but also for continued test-time learning from heterogeneous unlabeled deployment data.


\section*{Acknowledgments}
This work was supported by the Joint Funds of the National Natural Science Foundation of China \mbox{under Grant No.~U24A20327}.

\clearpage
\bibliography{\fatesourcepath refs}

\clearpage
\appendix
\section{Reproducibility and Experimental Protocols}
\label{app:implementation}

This appendix records labeled downstream finetuning, test-time updates, head-output mappings, and offline model selection.

\subsection{Models and Task Heads}

We use four base-size, 12-block vision transformers: DINOv3-B/16,
DINOv2-B/14, BEiT-B/16, and iBOT-B/16
\cite{simeoni2025dinov3,oquab2024dinov2,bao2021beit,zhou2021ibot}. All have
embedding dimension 768; their patch sizes are 16, 14, 16, and 16,
respectively. Each model starts from its released pretrained weights and is
then adapted to the labeled source task.
Classification attaches a linear 1,000-way classifier. Segmentation uses the
same 19-class MLP--GroupNorm decoder for all four backbones and reads four
intermediate transformer features. Depth uses a 256-bin metric-depth decoder.
Detection uses a torchvision RetinaNet with P2--P6 features, the native
sigmoid focal-loss classification head, and the native box-regression
head \cite{lin2017focal}.
Within each task--backbone cell in Table~\ref{tab:main-results}, NoAdapt and all adaptation methods load the same source checkpoint and task head.

\subsection{More Details on Datasets}

\paragraph{Classification.}
ImageNet-1K is the labeled source dataset. ImageNet-C applies 15 algorithmic
corruptions from noise, blur, weather, and digital categories at five severity
levels to the ImageNet validation images: Gaussian noise, shot noise, impulse
noise, defocus blur, glass blur, motion blur, zoom blur, snow, frost, fog,
brightness, contrast, elastic transformation, pixelation, and JPEG
compression. We use the hardest, severity-5 version of every corruption.
ImageNet-R contains non-photographic renditions of ImageNet classes, while
ImageNet-A contains naturally occurring images selected to be difficult for
standard ImageNet classifiers
\cite{deng2009imagenet,hendrycks2019benchmarking,hendrycks2021many,hendrycks2021natural}.
ImageNet-R and ImageNet-A retain their released ImageNet class indices and are
evaluated against the same 1,000-way source classifier.

\paragraph{Segmentation.}
Cityscapes supplies the labeled urban-scene source task
\cite{cordts2016cityscapes}. ACDC provides corresponding driving scenes under
fog, night, rain, and snow \cite{SDV21acdc}. Cityscapes-C applies common
algorithmic corruptions to the Cityscapes validation frames
\cite{kamann2021benchmarking}; our evaluation uses exactly the same 15
corruption types listed above for ImageNet-C. WildDash2 instead evaluates
naturally difficult driving scenes with diverse locations, weather,
illumination, and camera characteristics \cite{zendel2022unifying}. We use the
released 638-frame WildDash2 validation split and evaluate all three targets
with the fixed 19-class Cityscapes train-ID space.

\paragraph{Depth.}
NYUv2 and the KITTI Eigen split provide the labeled indoor and outdoor source
tasks, respectively \cite{silberman2012indoor,eigen2014depth}. The RoboDepth
benchmark constructs NYUDepth2-C and KITTI-C by corrupting the corresponding
RGB test images while retaining their paired depth targets
\cite{kong2023robodepth}. Its 18 corruption types are brightness, darkness,
fog, frost, snow, contrast, defocus blur, glass blur, motion blur, zoom blur,
elastic transformation, color quantization, Gaussian noise, impulse noise,
shot noise, ISO noise, pixelation, and JPEG compression. Following RoboDepth,
we evaluate NYUDepth2-C on all 654 indexed NYUv2 images under the 15 indoor
corruptions, which exclude fog, frost, and snow. KITTI-C uses all 18
types on the 652 valid KITTI Eigen-test images. Both settings use severity 5.
The corruptions change neither the source camera nor the metric depth labels;
target depth is accessed only by the evaluator.

\paragraph{Detection.}
The source detector is trained on COCO train2017 \cite{lin2014microsoft}.
COCO-C applies 15 common corruptions to COCO val2017, and Pascal-C applies the
same corruption family to the 4,952-image VOC2007 test split
\cite{michaelis2019benchmarking}. Both use exactly the 15 corruption types
listed above for ImageNet-C. Pascal-C uses the fixed mapping from the 20 VOC
categories to their COCO indices. COCO-O instead contains 6,782 images across
six natural distribution shifts---cartoon, handmade, painting, sketch, tattoo,
and weather \cite{mao2023coco}. Target bounding-box annotations are used only
by the evaluator.

\subsection{Evaluation Streams, Preprocessing, and Metrics}

Table~\ref{tab:dataset-protocols} records the complete target streams. A
corruption or natural domain is processed in its stored order unless a
different order is explicitly defined for an analysis below. Model and
optimizer state evolve within a condition and reset to the source state at its
boundary. The continual-stream analysis is the only exception.

\begin{table*}[t]
\centering
\footnotesize
\setlength{\tabcolsep}{3pt}
\begin{tabular}{@{}p{0.105\textwidth}p{0.12\textwidth}p{0.46\textwidth}p{0.24\textwidth}@{}}
\toprule
Task & Labeled source & Target evaluation streams & Reported metric and aggregation \\
\midrule
Classification
& ImageNet-1K
& ImageNet-C: 15 corruptions, severity 5, 50,000 images each; ImageNet-R:
30,000 images; ImageNet-A: 7,500 images.
& Top-1 accuracy. ImageNet-C is the unweighted mean over its 15 complete
corruption streams. \\
Segmentation
& Cityscapes
& ACDC: fog, night, rain, and snow, 400 images each; Cityscapes-C: 15
corruptions at severity 5, 500 validation images each; WildDash2: 638
validation images.
& 19-class mIoU. ACDC and Cityscapes-C are unweighted means over their four
conditions and 15 corruptions, respectively. \\
Depth
& NYUv2 (indoor) or KITTI Eigen (outdoor)
& NYU-C: 15 severity-5 corruptions with 654 indexed images each; KITTI-C: 18
severity-5 corruptions with 652 valid Eigen-test images each.
& AbsRel in metric depth. Each result aggregates all complete corruption
streams for the corresponding indoor or outdoor setting. \\
Detection
& COCO train2017
& COCO-C: 15 severity-5 corruptions with 5,000 validation images each;
COCO-O: six domains and 6,782 images; Pascal-C: 15 severity-5 corruptions with
4,952 images each.
& COCO AP@[.5:.95]. COCO-C and Pascal-C average over corruptions; COCO-O
reports the unweighted mean of its six domain AP values. \\
\bottomrule
\end{tabular}
\caption{Source tasks, complete target streams, sample counts, and metric aggregation. Each listed target condition resets model and optimizer state unless explicitly identified as a continual stream.}
\label{tab:dataset-protocols}
\end{table*}

\paragraph{Preprocessing and evaluation masks.}
Classification uses the checkpoint-matched ImageNet normalization and
$224{\times}224$ evaluation crop. Segmentation preserves the source decoder,
19-class train-ID mapping, and sliding-window geometry: DINOv3, BEiT, and iBOT
use $1024{\times}1024$ windows, while DINOv2 uses $1008{\times}1008$ windows
to respect its patch-14 grid. Ignore labels contribute neither to mIoU nor to
the supervised source loss. NYU predictions are evaluated in meters with the
promoted crop and validity mask over $[10^{-3},10]$\,m. KITTI uses the
652-image Eigen split, $352{\times}1120$ input, KB and Garg crops, and
$[10^{-3},80]$\,m evaluation range. The KITTI source-training mask
$d>1$\,m is not used at evaluation. Neither depth setting applies median or
target-statistic scale fitting. Detection reconstructs the transform,
resolution, padding, anchors, NMS, score threshold, and detections-per-image
from the source checkpoint. Pascal-C uses the fixed COCO-to-VOC class mapping
and COCO-style AP rather than VOC07 AP50.

\subsection{Labeled Downstream Finetuning}

Prepared checkpoints keep stochastic depth active with maximum rate $0.1$
throughout labeled downstream finetuning, following each backbone's native
block-wise schedule. Each source forward samples one path, and the ordinary
task loss updates the full backbone and head. This supervision prepares
sampled paths for later comparison; the restored full path is evaluated
separately.

\paragraph{Matched source preparation.}
For each task--backbone pair, source preparation follows its matched
deterministic downstream-finetuning recipe; the only methodological change is
to keep the backbone's native stochastic depth active during training. We select source checkpoints by the labeled source-validation metric. For DINOv3 indoor depth, we use the checkpoint at step 4,800 of the 38,400-step schedule. Table~\ref{tab:source-preparation} summarizes the finetuning
recipes; D3, D2, B, and iB abbreviate DINOv3, DINOv2, BEiT, and iBOT.

\begin{table*}[t]
\centering
\footnotesize
\setlength{\tabcolsep}{3pt}
\begin{tabular}{@{}p{0.14\textwidth}p{0.22\textwidth}p{0.56\textwidth}@{}}
\toprule
Task / model group & Head and source input & Finetuning optimization \\
\midrule
Classification, all
& Linear classifier; ImageNet-1K at $224^2$
& 10 epochs, batch 128, AdamW; backbone/head LR $2{\times}10^{-5}/2{\times}10^{-4}$, weight decay $10^{-2}$, label smoothing $0.1$, seed 2021. \\
Segmentation, all
& MLP--GN decoder; Cityscapes crops of $1024^2$ (D3/B/iB) or $1008^2$ (D2)
& 40k iterations, batch 4, AdamW; backbone/head LR $6{\times}10^{-5}/6{\times}10^{-4}$, weight decay $10^{-2}$, seed 2021. \\
Indoor depth, D3
& 256 linear depth bins; NYUv2 random crops of $416{\times}544$
& Step 4,800 of 38.4k iterations with effective batch 16, AdamW LR $3{\times}10^{-4}$ and weight decay $10^{-4}$, seed 321. \\
Indoor depth, D2/B/iB
& 256 linear depth bins; NYUv2 at $448^2$
& 38.4k iterations, batch 4, AdamW; backbone/head LR $2{\times}10^{-5}/2{\times}10^{-4}$, weight decay $10^{-2}$, seed 2021. \\
Outdoor depth, D3
& 256 linear depth bins; KITTI Eigen at $352{\times}1120$
& 50 epochs, batch 8, AdamW LR $2{\times}10^{-5}$, weight decay $10^{-2}$, seed 321. \\
Outdoor depth, D2/B/iB
& 256 linear depth bins; KITTI Eigen at $352{\times}1120$
& 50 epochs, batch 8, AdamW; backbone/head LR $2{\times}10^{-5}/2{\times}10^{-4}$, weight decay $10^{-2}$, seed 321. \\
Detection, D3
& RetinaNet; COCO train2017, multi-scale short side $512$--$704$, maximum 1024
& 12 epochs, AdamW; backbone/head LR $10^{-5}/10^{-4}$, weight decay $0.05$, seed 2021. \\
Detection, D2/B/iB
& RetinaNet; COCO train2017. D2/iB use multi-scale input; B uses $512^2$
& 12 epochs, AdamW. D2/iB use backbone/head LR $2{\times}10^{-5}/2{\times}10^{-4}$; B uses $10^{-5}/10^{-4}$; seed 2021. \\
\bottomrule
\end{tabular}
\caption{Labeled downstream finetuning configurations for the checkpoints used in the paper. All rows train the full backbone and task head with stochastic-depth rate $0.1$.}
\label{tab:source-preparation}
\end{table*}

Classification uses random resized cropping and horizontal flipping, followed
by a 10\%-warm-up cosine schedule and gradient-norm clipping at 1.0. The
segmentation and detection trainers likewise use linear warm-up followed by
cosine decay and clip the gradient norm at 1.0. During source training, we log
sampled-path diagnostics and optimize the supervised task loss alone.

\subsection{Test-Time Learning Protocol}

FATE emits the deterministic full-path prediction before adapting to the current batch. It caches the detached prediction as the anchor. Only normalization scales and shifts receive updates. BatchNorm layers, where present, keep their running statistics fixed. Classification, segmentation, and depth use SGD with momentum $0.9$. Standalone detection uses Adam with coefficients $(0.9,0.999)$. The maximum SD rate is $0.1$. We reset the model and optimizer at each ordinary condition boundary.

Classification uses batches of 64 images. Segmentation, depth, and standalone detection use batch size one. For sliding-window segmentation, we first run the full path on all windows and average overlapping probabilities for the scored image. We then revisit the windows in the same order, using their cached targets and one sampled probe per update. The updated weights first affect predictions on the next image.

\subsection{Task-Aligned Readouts}

For each task, a fixed readout $\mathcal R_{\mathcal T}$ maps corresponding
full-path and probe predictions to pairs of probability distributions. We
apply the same KL loss in Eq.~\eqref{eq:online-objective} to each pair,
with the full-path distribution detached.

\paragraph{Classification.}
There is one unit per image. Softmax maps the class logits to categorical full-path and probe distributions.

\paragraph{Semantic segmentation.}
FATE adapts on all non-padding output pixels. At each pixel, we convert the full-path prediction to a one-hot anchor and keep the probe distribution categorical. The KL loss then reduces to cross-entropy with the anchor class as the target. The evaluator excludes pixels marked with the ignore label.

\paragraph{Monocular depth.}
Each decoder location is a unit. For a vector of 256 decoder scores $s$, the comparison distribution is
\begin{equation}
q_k(s)=\frac{\operatorname{ReLU}(s_k)+0.1}
{\sum_j[\operatorname{ReLU}(s_j)+0.1]}.
\label{eq:depth-readout}
\end{equation}
We decode scalar depth by taking the expectation over fixed linear depth bins. During finetuning, the depth loss supervises the decoded scalar. At test time, FATE applies Eq.~\eqref{eq:depth-readout} to both paths and computes the KL divergence between their distributions at each decoder location. We apply the dataset validity and crop masks only when computing evaluation metrics.

\paragraph{Object detection.}
The mapping flattens full-path class logits over all images, FPN levels, and anchors. Anchor confidence is the maximum sigmoid class probability at each location. We retain locations with confidence at least $\tau_{\mathrm{det}}=0.001$ and, if necessary, keep the globally highest-scoring $K_{\mathrm{det}}=4096$ locations per batch. The probe is read at the same indices. At each retained location, softmax over foreground class logits defines the categorical comparison distribution; this distribution differs from RetinaNet's sigmoid focal-loss semantics and contains no explicit background logit. Box regression is outside the online objective. An empty selection produces no update. All standalone-FATE detection evaluations use batch size one, so the global cap is also a per-image cap.

\subsection{Baseline Instantiations}

The baselines in Table~\ref{tab:main-results} use the same source checkpoint, task model, target stream, evaluator, and condition-boundary reset as FATE.
We select learning rates as described in the next subsection. For other
hyperparameters, we follow each paper and its released configuration with
the task and architecture adjustments described below. Each baseline
updates the parameters specified by its original algorithm.
Unless stated otherwise, predictions are scored before the current update.

\paragraph{NoAdapt.}
The source model remains frozen and in evaluation mode throughout each target
stream; no optimizer or method state is created.

\paragraph{Tent~\cite{wang2021tent}.}
Tent uses deterministic forwarding and updates normalization affine parameters
by minimizing prediction entropy. Classification uses class softmax entropy,
depth uses the normalized 256-bin representation in
Eq.~\eqref{eq:depth-readout}, and detection uses independent Bernoulli entropy
at RetinaNet locations with anchor confidence at least $0.001$, capped at
4,096 locations per image. Segmentation instead uses hard pixel pseudo-labels
from the pre-update prediction and one adaptation pass over the cached
batch-one sliding-window crops. Classification, depth, and detection use
momentum-SGD, while segmentation uses Adam.

\paragraph{EATA~\cite{niu2022eata}.}
EATA retains Tent's task representation and normalization-affine update scope,
then applies its reliability threshold $0.4\log C$, redundancy threshold
$0.05$, and Fisher penalty with coefficient 2,000. Each checkpoint uses a
diagonal Fisher estimated from 2,000 clean source images with the corresponding
pseudo-label objective; structured-task artifacts use seed 321. Here $C$ is 1,000
for classification, 19 for segmentation, 256 for depth, and 2 for RetinaNet's
Bernoulli classes. An empty selection gives no update for segmentation and
detection. The depth entry uses the Fisher variant with a fallback to the current image if filtering leaves no valid sample. The Fisher regularizer remains active.

\paragraph{SAR~\cite{niu2023sar}.}
SAR retains reliability filtering and two-step SAM with $\rho=0.05$.
Classification follows the released EMA recovery rule. Depth and detection
use an SGD base optimizer and recovery threshold $0.2$; segmentation uses an
Adam base optimizer, fresh second-pass pixel filtering, and no EMA recovery.
Depth updates the complete normalization-affine set, whereas segmentation and
detection use the conservative subset that excludes the final backbone blocks
and final normalization layer. The depth and detection entries use fallback variants when the reliability filter yields an empty set. For depth this check applies to both SAM passes.

\paragraph{SPA~\cite{niu2025spa}.}
SPA constructs its prescribed weak and strong views with $\alpha=0.2$ and mask
ratio $0.2$. Classification uses $\gamma=0.4$ and updates normalization affine
parameters together with the projector and noise module, whose learning rates
are $5\times$ and $100\times$ the selected normalization rate. The structured
tasks use $\gamma=0.1$: segmentation applies categorical pixel KL with
confidence threshold $0.2$, depth applies same-position scalar-depth $\ell_1$
consistency with weight $0.01$, and detection applies Bernoulli class KL plus
same-anchor box-delta $\ell_1$ with weight $0.01$ and confidence threshold
$0.4$. Segmentation uses Adam; depth and detection use momentum-SGD.

\paragraph{Hybrid-TTA~\cite{park2024hybrid}.}
We use the released base WMA variant without the multi-scale/flip Hybrid-TTA++
extension. An unmasked EMA teacher supplies the scored pre-update prediction
and hard pixel target, while the student receives a coarse $32$-pixel mask
with ratio $0.6$. One Adam step minimizes student cross-entropy plus $0.3$
times the MIMA masked-RGB $\ell_1$ reconstruction loss, followed by a teacher
EMA update with coefficient $0.999$. The released ten-loss moving mean and
$1.1$ threshold control full versus adapter-only tuning; the first nine steps
use full tuning. Full tuning updates the entire student, while adapter tuning
updates only rank-5, zero-up-initialized parallel adapters. Our ViT port
preserves the 19-class MLP--GN head, inserts one adapter into each transformer
block, and feeds the head's four intermediate features to MIMA. DINOv3, BEiT,
and iBOT retain $1024$-pixel sliding geometry; DINOv2 retains $1008$ pixels and
maps the coarse mask to its patch-14 grid by nearest-neighbor assignment.

\paragraph{MIC~\cite{sojka2025adaptive}.}
MIC uses batch size one and an unmasked EMA teacher to provide a detached
continuous metric-depth target for a student receiving masked RGB. Mean
absolute depth error over nonzero teacher targets updates the full student
backbone and depth head with Adam; the gradient-frozen teacher is then updated
with EMA coefficient $0.999$ and produces the scored prediction. A $50\%$ mask
zeros $4{\times}4$ blocks in normalized RGB, and the camera scale-alignment
ratio is one because corruptions preserve the source camera. The paper masks
the input image, whereas its supplementary code masks tokens after patch
embedding; our VFM port follows the paper's image-space definition.

\paragraph{WHW~\cite{yoo2024and}.}
WHW was released for Detectron2 Faster R-CNN; our RetinaNet port preserves its
feature-alignment losses and adapter-only update rule. Each ViT block receives
a parallel $d\!\rightarrow\!d/32\!\rightarrow\!d$ adapter with its own
LayerNorm and ReLU. The down projection uses Kaiming initialization, and the
up projection and bias start at zero. The ViT, FPN, anchors, RetinaNet heads,
and input transform remain frozen.

For each checkpoint, image- and object-level source statistics are prepared
from the first 2,000 COCO train2017 images in image-ID order with seed 2021.
Image features are spatial means from P2--P6. Source object features use native
regressed proposals assigned to a ground-truth class at IoU above $0.5$, at
most 100 objects per image and class, and multi-level RoIAlign. Target objects
use sigmoid threshold $0.3$ and native class-wise NMS. We retain the released
class weighting, image-level Gaussian alignment, class-wise object alignment,
$\gamma=128$ target-mean update, and covariance regularization. We use the
full WHW variant (\emph{Ours}), which updates the adapters after every
logical batch of four consecutive images in stream order. SGD uses
momentum $0.9$, weight decay $0.05$, and gradient clipping at 5.

\paragraph{FATE+WHW.}
This composition retains WHW's source statistics, adapters, optimizer, batch
size, and feature-alignment losses, and adds the same categorical foreground
anchor--probe KL used by standalone detection FATE:
\[
\mathcal L_{\mathrm{FATE+WHW}}
=0.5\,\mathcal L_{\mathrm{WHW}}
+0.5\,\mathcal L_{\mathrm{FATE}}.
\]
We detach the deterministic detector output and evaluate the probe at the
same selected locations. Both losses update only the WHW adapters.
The RetinaNet head stays frozen.

\begin{table*}[t]
\centering
\footnotesize
\setlength{\tabcolsep}{3pt}
\begin{tabularx}{\textwidth}{@{}lXcl@{}}
\toprule
Task & Offline selection data & Metric & Evaluation targets \\
\midrule
Classification & ImageNet-C, Gaussian noise, first 200 batches of 64 images. DINOv3 FATE uses all 15 corruptions. & Top-1 & IN-C, IN-R, IN-A \\
Segmentation & ACDC fog, first 100 images. DINOv3 FATE uses the full 400-image stream. & mIoU & ACDC, City-C, WD2 \\
Indoor depth & Six NYU-C corruptions, 654 images each. & AbsRel & NYU-C \\
Outdoor depth & Six KITTI-C corruptions, 652 images each. & AbsRel & KITTI-C \\
Detection & COCO-C, Gaussian noise, 5,000 images. FATE+WHW uses the first 500 images. & AP & COCO-C, COCO-O, Pascal-C \\
\bottomrule
\end{tabularx}
\caption{Offline learning-rate selection for the main comparisons. Synthetic corruptions use severity 5. The reported results include the streams used for selection. Rates transfer unchanged to the other benchmarks in the same row.}
\label{tab:selection-protocol}
\end{table*}

\paragraph{TTT and TTT++~\cite{sun2020test,liu2021ttt++}.}
These source-prepared baselines are evaluated only on DINOv3-B/16 ImageNet-C.
TTT jointly trains the classifier and a four-way rotation task with equal
source-loss weights. Blocks 0--8 are shared and blocks 9--11 are duplicated;
online rotation updates the shared prefix and rotation branch but not the
classification suffix or head. TTT++ jointly trains the native task and a
SimCLR objective with source weight $0.1$, a
$768\!\rightarrow\!768\!\rightarrow\!128$ projector, and temperature $0.5$.
It prepares source first- and second-order statistics at the encoder and raw
projector outputs, then updates only the encoder with target contrastive and
mean/CORAL alignment. Both ports use 64 distinct images per batch, pre-update
scoring, and complete model, optimizer, and feature-queue resets at corruption
boundaries.

For the second pair of rows in Table~\ref{tab:source-prepared-baselines}, we initialize the backbone and classifier of each method with the SD-on weights used by FATE. We then train the backbone, classifier, and auxiliary components jointly for ten more epochs using the respective objectives above. These joint runs use an effective batch size of 128, the classification AdamW schedule in Table~\ref{tab:source-preparation}, and SD disabled. TTT++ recomputes its source statistics after training. Both methods retain their original online learning rates.

\subsection{Hyperparameter Selection and Reporting}

Table~\ref{tab:selection-protocol} lists the selection data for the main experiments. We use target labels offline to compare learning rates and evaluate results. The online update receives only unlabeled inputs. We maximize top-1 accuracy, mIoU, or AP and minimize AbsRel. The candidate rates and selection budgets vary by method and backbone. Table~\ref{tab:baseline-selected-lrs} reports the rates used for evaluation.

\paragraph{Classification.}
For Tent, EATA, SAR, and SPA, we evaluate the initial grid
$\{10^{-5},3{\times}10^{-5},10^{-4},3{\times}10^{-4},10^{-3},3{\times}10^{-3},10^{-2}\}$
on Gaussian noise, with an additional candidate for a boundary optimum. FATE uses the complete severity-5 ImageNet-C suite for DINOv3 and the first 200 Gaussian-noise batches for the other backbones. Appendix~\ref{app:heldout} tests selection on disjoint corruption types. TTT uses a fixed rate of $10^{-3}$ and TTT++ uses $10^{-4}$ selected on Gaussian noise. Those two baselines are evaluated on ImageNet-C only.

\begin{table*}[t]
\centering
\footnotesize
\setlength{\tabcolsep}{2.5pt}
\renewcommand{\arraystretch}{1.05}
\begin{tabular}{@{}llcccc>{\raggedright\arraybackslash}p{0.30\textwidth}c@{}}
\toprule
Task & VFM & Tent & EATA & SAR & SPA & Task-specific baseline(s) & FATE \\
\midrule
Classification & DINOv3 & $3{\times}10^{-3}$ & $10^{-3}$ & $10^{-2}$ & $3{\times}10^{-3}$ & TTT: $10^{-3}$; TTT++: $10^{-4}$ & $10^{-2}$ \\
& DINOv2 & $10^{-2}$ & $3{\times}10^{-4}$ & $3{\times}10^{-2}$ & $10^{-3}$ & --- & $5{\times}10^{-2}$ \\
& BEiT & $10^{-2}$ & $10^{-2}$ & $10^{-2}$ & $10^{-2}$ & --- & $5{\times}10^{-2}$ \\
& iBOT & $3{\times}10^{-2}$ & $3{\times}10^{-3}$ & $3{\times}10^{-2}$ & $3{\times}10^{-3}$ & --- & $5{\times}10^{-2}$ \\
\midrule
Segmentation & DINOv3 & $3{\times}10^{-5}$ & $3{\times}10^{-5}$ & $3{\times}10^{-5}$ & $10^{-4}$ & Hybrid-TTA: $10^{-4}$ & $2{\times}10^{-3}$ \\
& DINOv2 & $3{\times}10^{-4}$ & $3{\times}10^{-3}$ & $10^{-3}$ & $10^{-3}$ & Hybrid-TTA: $3{\times}10^{-5}$ & $3{\times}10^{-3}$ \\
& BEiT & $10^{-4}$ & $10^{-5}$ & $3{\times}10^{-4}$ & $3{\times}10^{-3}$ & Hybrid-TTA: $3{\times}10^{-5}$ & $3{\times}10^{-3}$ \\
& iBOT & $3{\times}10^{-4}$ & $10^{-5}$ & $3{\times}10^{-4}$ & $10^{-3}$ & Hybrid-TTA: $3{\times}10^{-5}$ & $3{\times}10^{-3}$ \\
\midrule
Depth, indoor & DINOv3 & $10^{-5}$ & $10^{-4}$ & $10^{-5}$ & $10^{-3}$ & MIC: $10^{-5}$ & $10^{-3}$ \\
& DINOv2 & $10^{-6}$ & $10^{-6}$ & $10^{-6}$ & $10^{-5}$ & MIC: $10^{-6}$ & $3{\times}10^{-3}$ \\
& BEiT & $10^{-4}$ & $10^{-4}$ & $10^{-4}$ & $10^{-6}$ & MIC: $10^{-6}$ & $10^{-4}$ \\
& iBOT & $10^{-6}$ & $10^{-6}$ & $10^{-6}$ & $10^{-3}$ & MIC: $10^{-5}$ & $10^{-2}$ \\
\midrule
Depth, outdoor & DINOv3 & $10^{-6}$ & $10^{-6}$ & $10^{-6}$ & $10^{-6}$ & MIC: $10^{-5}$ & $10^{-3}$ \\
& DINOv2 & $10^{-6}$ & $10^{-6}$ & $10^{-6}$ & $10^{-6}$ & MIC: $10^{-6}$ & $2{\times}10^{-1}$ \\
& BEiT & $10^{-6}$ & $10^{-6}$ & $10^{-6}$ & $10^{-6}$ & MIC: $10^{-5}$ & $10^{-2}$ \\
& iBOT & $10^{-6}$ & $10^{-6}$ & $10^{-6}$ & $10^{-3}$ & MIC: $10^{-6}$ & $10^{-1}$ \\
\midrule
Detection & DINOv3 & $10^{-6}$ & $10^{-5}$ & $10^{-5}$ & $10^{-4}$ & WHW: $10^{-3}$; FATE+WHW: $2{\times}10^{-4}$ & $3{\times}10^{-5}$ \\
& DINOv2 & $10^{-6}$ & $10^{-5}$ & $10^{-6}$ & $10^{-5}$ & WHW: $10^{-4}$; FATE+WHW: $5{\times}10^{-5}$ & $10^{-5}$ \\
& BEiT & $10^{-6}$ & $10^{-6}$ & $10^{-5}$ & $10^{-5}$ & WHW: $10^{-4}$; FATE+WHW: $10^{-4}$ & $3{\times}10^{-5}$ \\
& iBOT & $10^{-6}$ & $10^{-5}$ & $10^{-5}$ & $10^{-5}$ & WHW: $10^{-4}$; FATE+WHW: $10^{-3}$ & $10^{-5}$ \\
\bottomrule
\end{tabular}
\caption{Online learning rates by task and backbone. The classification rates for TTT and TTT++ apply to both initializations in Table~\ref{tab:source-prepared-baselines}. The held-out corruption experiment in Appendix~\ref{app:heldout} uses a separate rate.}
\label{tab:baseline-selected-lrs}
\end{table*}

\paragraph{Semantic segmentation.}
We select learning rates on ACDC fog and reuse them on all four ACDC conditions, Cityscapes-C, and WildDash2. The Hybrid-TTA control in Appendix~\ref{app:hybrid} retains the original rate for each backbone.

\paragraph{Depth estimation.}
The indoor selection streams are contrast, defocus blur, glass blur, motion blur, zoom blur, and color quantization. The outdoor streams are fog, contrast, defocus blur, Gaussian noise, color quantization, and pixelation. We minimize mean AbsRel across the six streams. The indoor FATE grid is $\{10^{-4},3{\times}10^{-4},10^{-3},3{\times}10^{-3},10^{-2},3{\times}10^{-2},10^{-1}\}$. Outdoor candidates vary by backbone. For DINOv3 and iBOT on KITTI-C we transfer the FATE rates from earlier source checkpoints to the final ones without repeating selection.

\paragraph{Object detection.}
We select by AP on COCO-C Gaussian noise and use the resulting rates on all COCO-C corruptions, COCO-O, and Pascal-C. WHW uses the full 5,000-image selection stream and FATE+WHW uses the first 500 images. Both methods use logical batches of four images. The initial WHW grid is $\{10^{-5},10^{-4},10^{-3},10^{-2}\}$. The FATE+WHW grid is $\{2.5{\times}10^{-5},5{\times}10^{-5},10^{-4},2{\times}10^{-4},5{\times}10^{-4},10^{-3}\}$.

\subsection{Protocols for Further Analysis and Ablations}

\paragraph{Challenging classification streams.}
All four settings use DINOv3-B/16, severity-5 ImageNet-C, source checkpoint
seed 2021, the same corruption files as the main evaluation, and
predict-then-update evaluation. The first three settings use batch size 64.
Following the released SAR construction~\cite{niu2023sar}, label shift builds
the same fixed 100,000-index stream separately on each corruption. The stream
cycles through a seed-2021 permutation of the 1,000 classes; while a class is
dominant, its sampling probability is 500,000 times that of each other class.
Images of the sampled class are drawn with replacement, so an image may recur.
The resulting index order is not reshuffled, and model and optimizer state
reset before the next corruption.

Mixed shifts concatenate all 15 50,000-image corruptions and apply one
seed-2021 global permutation, producing a single 750,000-image interleaved
stream with no within-stream reset. The continual setting instead preserves
contiguous domain blocks in the fixed order Gaussian, shot, impulse, defocus,
glass, motion, and zoom blur, followed by snow, frost, fog, brightness,
contrast, elastic transform, pixelation, and JPEG compression. Images are
shuffled with seed 2021 within each 50,000-image block, while model and
optimizer state carry across the 14 boundaries between the 15 domains. The batch-one setting
uses all 50,000 images from each corruption, restores the ordinary
per-corruption reset, and uses one image per prediction and subsequent update.
For FATE, independent Bernoulli path sampling retains a non-degenerate
stochastic probe at batch size one.

Label and mixed shifts use learning rate $10^{-2}$ for FATE and $10^{-3}$ for
Tent, EATA, and SAR. The continual stream uses $10^{-2}$ for FATE,
$3{\times}10^{-3}$ for Tent, $10^{-3}$ for EATA, and $10^{-2}$ for SAR.
At batch size one, FATE uses $1.5625{\times}10^{-4}$; Tent and EATA use
$1.5625{\times}10^{-5}$, and SAR uses $3.125{\times}10^{-5}$. All remaining
method settings are unchanged. Label shift and batch-one results are the
unweighted means of the 15 per-corruption top-1 accuracies. Mixed and continual
results are top-1 accuracy over their respective 750,000-image streams; the
continual per-domain values in Table~\ref{tab:detail-challenging-streams} are
computed over the corresponding 50,000-image blocks.

\paragraph{Source-preparation controls.}
The stochastic-depth control compares two DINOv3-B/16 source checkpoints
trained by the same labeled ImageNet recipe with maximum source rate 0 or
0.1. It evaluates NoAdapt, Tent, EATA, SAR, SPA, and FATE on complete
ImageNet-C, ImageNet-R, and ImageNet-A with each method's online configuration
held fixed. Table~\ref{tab:source-preparation-control} weights all three datasets equally.
Figure~\ref{fig:sd-corruptions} averages the paired accuracy differences
(SD on minus SD off) over the 15 ImageNet-C corruptions.
The source-update-scope ablation keeps the rate-0.1 recipe and
changes only which source parameters receive the labeled task gradient:
classifier head only, classifier plus normalization affine parameters, or
backbone plus classifier. Deployment always returns to FATE's
normalization-affine-only update scope and the same complete ImageNet-C
evaluation.

\paragraph{Anchor, gradient routing, and probe rate.}
The interface ablation uses DINOv3-B/16 and changes only the anchor path or
whether the anchor is detached. The canonical full-to-stochastic row evaluates
the full path once, detaches it, and updates from one independently sampled
probe. The stochastic-to-stochastic row samples separate anchor and probe
paths and detaches the anchor. The no-stop-gradient row keeps the
full-to-stochastic pair but differentiates through both sides of the KL.
Source checkpoints, online learning rates, update scopes, target ordering,
resets, and evaluators remain fixed within each of ImageNet-C, NYU-C, and
COCO-O. The probe-rate study similarly changes only the online maximum
stochastic-depth rate among 0.05, 0.10, and 0.20. Prepared and unprepared
checkpoints use matched evaluation streams; source preparation itself remains
at rate 0.1 for the prepared model.

\paragraph{Path-seed stability.}
The stability study fixes source checkpoint, target order, and all
hyperparameters, and changes only the runtime path seed among 2021, 2022, and
2023. It uses complete ImageNet-R, WildDash2, NYU-C, and COCO-O evaluations.
The final column reports the arithmetic mean and sample standard deviation
over the three path seeds.

\paragraph{ImageNet-R stream.}
In Figure~\ref{fig:imagenet-r-stream}, all methods use the same checkpoint and
image order. We score predictions before each update over 468 batches of 64
images and a final batch of 48. Curves start at batch 20 (1,280 images).
Markers denote every 80th batch and the final batch. The FATE endpoint
corresponds to path seed 2021 in Table~\ref{tab:path-seed-stability}.
The Standard bars in Figure~\ref{fig:distillation} use Table~\ref{tab:main-results}.

\subsection{Efficiency Measurement}
\label{app:timing}

Table~\ref{tab:adaptation-overhead} reports mean batch latency and peak allocated memory on a single NVIDIA A100 PCIe (40\,GB). We fix the image order across methods. We time prediction and any online updates with synchronized CUDA events, excluding decoding, input transfer, model loading, and setup such as Fisher estimation.

\paragraph{Classification.}
We reset DINOv3-B/16 for each of three runs on ImageNet-R. Each run uses 20 warm-up batches and 100 timed batches of 64 images. We report the mean of the three memory peaks, including warm-up.

\paragraph{Segmentation, depth, and detection.}
We cache ten images per stream for DINOv2-B/14 (ACDC fog, NYU-C contrast at severity 5, and COCO-O weather). After five warm-up batches, we cycle through the cache for three consecutive blocks of 20 images without resetting the model. We measure peak memory over all 60 timed images. WHW groups consecutive images into batches of four, giving five updates per block. Its 831.2\,ms per batch averages 207.8\,ms per image. All other methods process one image at a time. Segmentation includes all six windows per image. MIC timing includes the student update, the EMA update, and the final teacher prediction. EATA updates on two inputs for ACDC and four for COCO-O, taking four optimizer steps per stream. SPA takes 54 steps on COCO-O. EATA on depth and SAR on depth and detection use the fallback rules above.

\subsection{Diagnostics for Figure~\ref{fig:stochastic-interfaces}}

Panel (a) uses the complete ImageNet validation set for both source checkpoints. Full-path accuracy is computed once. Sampled-path accuracy is the mean of three independently sampled stochastic-path accuracies, with matched runtime rate $0.1$.

Panel (b) evaluates all 50,000 ImageNet-C Gaussian-noise images at severity 5 in the same seeded order with batch size 64, producing 781 full batches and a final batch of 16. The prepared and unprepared checkpoints use matched path seeds. For this offline comparison, we hold each checkpoint fixed and compute two gradients per batch with respect to the normalization scales and shifts updated online. We use one sampled path for the FATE gradient and the full path with target labels for the supervised cross-entropy gradient. The histogram treats each batch as one observation.

Panel (c) reports NoAdapt and FATE from each source checkpoint, averaged over all 15 ImageNet-C corruptions at severity 5 with a reset between corruptions.

\begin{table*}[t]
\centering
\footnotesize
\setlength{\tabcolsep}{3pt}
\begin{tabular*}{\textwidth}{@{\extracolsep{\fill}}lrrrrrrr@{}}
\toprule
& & \multicolumn{2}{c}{5\% of source images}
& \multicolumn{3}{c}{One full source epoch} & \\
\cmidrule(lr){3-4}\cmidrule(lr){5-7}
Corruption & SD off & Labels & Soft & Labels & Hard & Soft & Standard \\
\midrule
\faterows{preparation-details}
\bottomrule
\end{tabular*}
\caption{ImageNet-C top-1 accuracy (\%) with FATE on DINOv3-B/16. The \emph{SD off} and \emph{Standard} columns use the classifiers finetuned without and with stochastic depth, respectively. The five middle columns start from the SD-off classifier and enable SD during additional training. \emph{Labels} uses ground-truth supervision. \emph{Hard} and \emph{Soft} use the frozen classifier's top class and class distribution, respectively.}
\label{tab:distill-details}
\end{table*}

\section{Additional Experiments}
\label{app:additional}

\subsection{Preparing an Existing Classifier}
\label{app:distill}

The standard FATE recipe enables stochastic depth (SD) during labeled finetuning. For a classifier already finetuned with SD disabled, we ask how much additional source supervision is needed to prepare the sampled paths. We compare three choices of training target and two source data budgets in Table~\ref{tab:distill-details}.

\paragraph{Training targets.}
We initialize the teacher and student from the same DINOv3-B/16 classifier. The teacher runs the full path with frozen weights. The student samples paths at a maximum SD rate of $0.1$ and updates both the backbone and the classifier. Both networks see the same augmented image. The soft target is the teacher's softmax distribution at temperature one. We minimize the KL divergence from this distribution to the student's prediction. The hard target is the teacher's most probable class. For hard targets and ground-truth labels, we use cross-entropy with label smoothing of $0.1$.

\paragraph{Training budget.}
We use AdamW with a batch size of 128, learning rates of $2{\times}10^{-5}$ for the backbone and $2{\times}10^{-4}$ for the head, weight decay of $0.01$, and gradient clipping at 1. We warm up for the first 10\% of steps and then apply cosine decay. One full ImageNet-1K epoch takes 10,009 steps. For the smaller budget, we use class labels to sample 64 images per class and train for 500 steps, visiting each image once. Full-epoch distillation uses only the source images and the frozen teacher. We discard the teacher before deployment and run FATE with a learning rate of $0.01$ for every condition.

\paragraph{Results.}
With one full epoch, accuracies range from 67.68\% with ground-truth labels to 68.08\% with soft targets. With 64,000 images, soft targets yield 61.00\%. For seed 2021, accuracy varies more with the number of source images than with the choice of training target. The largest improvements over direct deployment occur for the three noise corruptions, where accuracy rises from below 6\% to above 55\% with one epoch of soft targets.

\paragraph{ImageNet-R and ImageNet-A.}
Figure~\ref{fig:distillation} shows how self-distillation changes FATE accuracy at each data budget. We use the classifiers finetuned with and without stochastic depth as reference points. We reset the model and optimizer between datasets. For each batch, we compute \mbox{top-1} accuracy over all 1,000 ImageNet classes before updating the model. With 5\% of the source data, the gap to standard FATE is 3.72 points on ImageNet-R and 10.97 points on ImageNet-A. One full epoch closes the gap on ImageNet-R and reduces it to 2.00 points on ImageNet-A.

\subsection{Learning-Rate Transfer Across Corruptions}
\label{app:heldout}

To separate the corruption types used for learning-rate selection from those used for evaluation, we select one rate for DINOv3-B/16 FATE on four additional ImageNet-C corruptions. We use speckle noise, spatter, Gaussian blur, and saturation at severity 5, with 200 batches of 64 images per corruption. The underlying ImageNet images can overlap across corruption types.

We evaluate $\{0.0001,0.0003,0.001,0.003,0.01,0.03\}$ by mean top-1 accuracy on the four selection corruptions. The best rate, $0.03$, lies at the upper endpoint and remains best after testing $0.05$. Table~\ref{tab:heldout} shows that the higher rate yields similar accuracy on ImageNet-C and higher accuracy on ImageNet-R and ImageNet-A. Table~\ref{tab:main-results} retains the original rate of $0.01$.

\begin{table}[htbp]
\centering
\footnotesize
\setlength{\tabcolsep}{2pt}
\begin{tabular*}{\columnwidth}{@{\extracolsep{\fill}}lcrrrr@{}}
\toprule
Selection & LR & IN-C & IN-R & IN-A & Mean \\
\midrule
\faterows{lr-transfer}
\bottomrule
\end{tabular*}
\caption{Top-1 accuracy (\%) with two offline selection protocols for FATE. We freeze each rate across ImageNet-C, -R, and -A and weight the three datasets equally.}
\label{tab:heldout}
\end{table}

\subsection{Depth Adaptation with a DPT Decoder}
\label{app:dpt}

We replace the depth head with a DPT decoder~\cite{ranftl2021vision} and retain the 256-bin output and the same FATE update. We attach each decoder to the same SD-prepared DINOv2-B/14 backbone. The original head retains its source weights. The DPT variant uses NYUv2-pretrained fusion layers and a newly initialized output layer. We freeze the backbone and train each decoder for five additional epochs on the same 23,020 source pairs, with SD active. We use AdamW, a learning rate of $2{\times}10^{-4}$, batch size four, and 28,775 updates. We select the epoch with lowest AbsRel on 1,211 source pairs reserved for this stage. Both heads reach their lowest AbsRel at epoch five. The backbone saw the validation pairs during its original training.

\begin{table}[htbp]
\centering
\footnotesize
\setlength{\tabcolsep}{2pt}
\begin{tabular*}{\columnwidth}{@{\extracolsep{\fill}}llrrr@{}}
\toprule
Decoder & Method & AbsRel $\downarrow$ & RMSE $\downarrow$ & $\delta_1$ $\uparrow$ \\
\midrule
\faterows{depth-heads}
\bottomrule
\end{tabular*}
\caption{Depth estimation on the 15 severity-5 NYU-C corruptions after equal additional decoder training. Each NoAdapt--FATE pair shares its starting weights. $\delta_1$ is the fraction of valid pixels with a predicted-to-true depth ratio between $1/1.25$ and $1.25$.}
\label{tab:dpt}
\end{table}

We use all 654 images per corruption, batch size one, and a FATE learning rate of $0.003$. FATE reduces AbsRel with both decoders (Table~\ref{tab:dpt}). With DPT, it also lowers RMSE from 0.7397 to 0.6775 and raises $\delta_1$ from 0.5987 to 0.6400. The decoders differ in pretraining history, so we compare FATE with NoAdapt within each pair.

\subsection{Parameter Updates in Hybrid-TTA}
\label{app:hybrid}

We restrict Hybrid-TTA to updating only normalization scales and shifts on BEiT and iBOT. The adapters and reconstruction module stay frozen in both branches of its update rule. We preserve the reconstruction loss, learning rate of $3{\times}10^{-5}$, and teacher moving-average coefficient of $0.999$. We reset between the four 400-image ACDC domains.

\begin{table}[htbp]
\centering
\footnotesize
\setlength{\tabcolsep}{3pt}
\begin{tabular*}{\columnwidth}{@{\extracolsep{\fill}}lrrr@{}}
\toprule
& \multicolumn{2}{c}{Hybrid-TTA} & FATE \\
\cmidrule(lr){2-3}\cmidrule(l){4-4}
Backbone & Original & Norm only & Norm only \\
\midrule
\faterows{hybrid-scope}
\bottomrule
\end{tabular*}
\caption{Mean mIoU (\%) on ACDC. Original Hybrid-TTA switches between full and adapter updates. The last two columns restrict updates to normalization parameters.}
\label{tab:hybrid-norm}
\end{table}

Hybrid-TTA leads FATE on both backbones under its original update rule (Table~\ref{tab:hybrid-norm}). Restricting its updates to normalization parameters lowers mIoU to 53.67\% on BEiT and 47.40\% on iBOT, below FATE at the same update scope.

\section{Formal Analysis}
\label{app:proofs}

This appendix proves Theorem~\ref{thm:source-prepared-alignment} in the main
paper, whose central conclusion is
\(\lVert\mathbb E[g_{\mathrm{pre}}]\rVert_2\leq\epsilon\). The argument first
bounds the full--probe mismatch that already exists on source inputs and then
transfers that bound through the probe Jacobian. We also give the exact
worst-case interpretation of the resulting alignment bound and state the
additional conditions required for a finite FATE step to improve the supervised
target objective.

\subsection{Assumptions and Scope at a Glance}

Table~\ref{tab:theory-assumptions} summarizes the assumptions for the mismatch
bound, gradient alignment, and finite-step improvement. The source risks bound
the mismatch between the two paths before deployment. Positive expected
alignment also depends on how the paths respond to the target shift.

\begin{table*}[t]
\centering
\setlength{\tabcolsep}{4pt}
\begin{tabular}{@{}p{0.23\textwidth}p{0.42\textwidth}p{0.29\textwidth}@{}}
\toprule
Condition & Formal role & Consequence \\
\midrule
Paired label-preserving shift
& The target example is written as $Tx$ with the same label as $x$; the path
mask is independent of $(x,y)$ and the same realization is used in the
source--target residual decomposition.
& Equation~\eqref{eq:app-residual-decomposition} isolates how the prediction
gap between the two paths changes under the shift. \\
Controlled full- and sampled-path source risks
& At the checkpoint under analysis, $R_a^s$ and $R_p^s$ bound the source
full--probe residual through Pinsker's and Jensen's inequalities.
& $\epsilon=C(\sqrt{2R_a^s}+\sqrt{2R_p^s})$ depends on both source risks. \\
Bounded probe sensitivity
& $\lVert {J_m^p(Tx)}^\top\rVert_{1\rightarrow2}\leq C$ transfers an
output-space mismatch bound to the online parameter-gradient space.
& Bounds the mean pre-existing component by $\epsilon$. \\
Positive shift-responsive margin
& $\langle g_T,\mathbb E[g_{\mathrm{shift}}]\rangle>
\lVert g_T\rVert_2\epsilon$ is equivalent to $\gamma>0$.
& If $\gamma>0$, the expected FATE gradient has a positive inner product
with the target gradient. \\
Smooth target risk and finite second moment
& For a constant $L>0$, $R_T$ is $L$-smooth along every realized update
segment almost surely, and
$M_F=\mathbb E\lVert g_F\rVert_2^2<\infty$.
& If $\gamma>0$, then for $0<\eta<2\gamma/(LM_F)$, one stochastic FATE step
decreases expected supervised target risk. \\
\bottomrule
\end{tabular}
\caption{Assumptions used in the formal analysis and the precise conclusion supported by each. The categorical certificate is exact for softmax units; the structured-output mappings are discussed separately below.}
\label{tab:theory-assumptions}
\end{table*}

\subsection{Formal Setup and Notation}

Let \((x,y)\sim\mathcal D_s\), where \(\mathcal D_s\) is the labeled source
distribution. We use \(Tx\) for a shifted version of \(x\) that retains label
\(y\). The target distribution is the law of \((Tx,y)\). We sample a mask
\(m\sim\mathcal M\) independently of \((x,y)\) and use the same mask for
\(x\) and \(Tx\) in the analysis. At deployment, FATE computes both
predictions from \(Tx\) alone. Unless a subscript states otherwise,
\(\mathbb E\) denotes expectation over the joint law
\[
(x,y)\sim\mathcal D_s,\qquad m\sim\mathcal M.
\]
All quantities are evaluated at a fixed online checkpoint \(\Omega\). Source
preparation directly motivates the bound at the initial deployed checkpoint.
The theorem applies at any later checkpoint that satisfies the same
assumptions on source risk and probe sensitivity. For clarity, first
consider a single \(K\)-class softmax output.
Let
\[
\begin{aligned}
q_\Omega^a(v)&\in\Delta^{K-1},\\
q_{\Omega,m}^p(v)
&=\operatorname{softmax}(z_{\Omega,m}^p(v))
\in\Delta^{K-1}.
\end{aligned}
\]
denote the full-path anchor and sampled-path probe on input \(v\). For the target input \(Tx\),
\begin{equation}
\mathcal L_F(\Omega;Tx,m)
=D_{\mathrm{KL}}\!\left(
\operatorname{sg}(q_\Omega^a(Tx))\,\|\,q_{\Omega,m}^p(Tx)
\right).
\label{eq:app-fate-objective}
\end{equation}
Writing \(r=q_\Omega^a(Tx)\) and \(z=z_{\Omega,m}^p(Tx)\), the terms depending on \(z\) are
\[
-\sum_{k=1}^K r_k\log\operatorname{softmax}(z)_k
=-\sum_{k=1}^K r_kz_k+\log\sum_{j=1}^K e^{z_j},
\]
because \(\sum_k r_k=1\). Hence
\begin{equation}
\nabla_z\mathcal L_F
=\operatorname{softmax}(z)-r
=q_{\Omega,m}^p(Tx)-q_\Omega^a(Tx).
\label{eq:app-logit-gradient}
\end{equation}
With
\[
J_m^p(Tx):=
\frac{\partial z_{\Omega,m}^p(Tx)}{\partial\Omega},
\]
the stop-gradient routing and chain rule give
\begin{equation}
g_F(Tx,m):=\nabla_\Omega\mathcal L_F
={J_m^p(Tx)}^\top
\left[q_m^p(Tx)-q^a(Tx)\right],
\label{eq:app-parameter-gradient}
\end{equation}
where \(\Omega\) is suppressed on the right-hand side.

Let \(\pi_y\in\Delta^{K-1}\) be the supervised source-label distribution, including a label-smoothed target when used by source training. Define
\begin{equation}
\begin{aligned}
R_a^s
&:=\mathbb E_{(x,y)\sim\mathcal D_s}
D_{\mathrm{KL}}(\pi_y\|q^a(x)),\\
R_p^s
&:=\mathbb E_{\substack{(x,y)\sim\mathcal D_s\\m\sim\mathcal M}}
D_{\mathrm{KL}}(\pi_y\|q_m^p(x)).
\end{aligned}
\label{eq:app-source-path-risks}
\end{equation}
The expected supervised target objective, used only for analysis, and its
gradient are
\begin{equation}
\begin{aligned}
R_T(\Omega)
&:=\mathbb E_{(x,y)\sim\mathcal D_s}
\ell_T(q_\Omega^a(Tx),y),\\
g_T&:=\nabla_\Omega R_T(\Omega).
\end{aligned}
\label{eq:app-target-risk}
\end{equation}
For a linear map \(A:\mathbb R^K\to\mathbb R^{\dim(\Omega)}\), the operator norm used below is
\begin{equation}
\lVert A\rVert_{1\rightarrow2}
:=\sup_{v\neq0}\frac{\lVert Av\rVert_2}{\lVert v\rVert_1}.
\label{eq:app-operator-norm}
\end{equation}

\subsection{Source-Loss Control of Pre-Existing Path Mismatch}

Define
\[
b_m(x):=q_m^p(x)-q^a(x).
\]

\begin{proposition}[Source-loss mismatch bound]
\label{prop:app-source-risk-mismatch}
Under the setup above,
\begin{equation}
\mathbb E\lVert b_m(x)\rVert_1
\leq\sqrt{2R_a^s}+\sqrt{2R_p^s}.
\label{eq:app-source-risk-mismatch}
\end{equation}
\end{proposition}

\noindent\textit{Proof.}
For every source pair \((x,y)\) and mask \(m\), the triangle inequality gives
\begin{align}
\lVert b_m(x)\rVert_1
&=\lVert q_m^p(x)-q^a(x)\rVert_1\notag\\
&\leq
\lVert q_m^p(x)-\pi_y\rVert_1
+\lVert q^a(x)-\pi_y\rVert_1.
\label{eq:app-triangle}
\end{align}
Pinsker's inequality states that for categorical distributions \(u\) and \(v\),
\[
\lVert u-v\rVert_1
\leq\sqrt{2D_{\mathrm{KL}}(u\|v)}.
\]
Applying it to the two terms in Eq.~\eqref{eq:app-triangle} yields
\begin{align}
\lVert b_m(x)\rVert_1
&\leq
\sqrt{2D_{\mathrm{KL}}(\pi_y\|q_m^p(x))}
\notag\\
&\quad+
\sqrt{2D_{\mathrm{KL}}(\pi_y\|q^a(x))}.
\label{eq:app-pinsker}
\end{align}
Taking expectation over \((x,y,m)\), and using the concavity of the square root in Jensen's inequality for each nonnegative KL term, gives
\begin{align}
\mathbb E\lVert b_m(x)\rVert_1
&\leq
\mathbb E\sqrt{2D_{\mathrm{KL}}(\pi_y\|q_m^p(x))}
\notag\\
&\quad+
\mathbb E\sqrt{2D_{\mathrm{KL}}(\pi_y\|q^a(x))}
\notag\\
&\leq
\sqrt{2\mathbb E D_{\mathrm{KL}}(\pi_y\|q_m^p(x))}
\notag\\
&\quad+
\sqrt{2\mathbb E D_{\mathrm{KL}}(\pi_y\|q^a(x))}
\notag\\
&=\sqrt{2R_p^s}+\sqrt{2R_a^s}.
\end{align}
The anchor term is independent of \(m\), so its joint expectation equals its expectation over \(\mathcal D_s\). This proves Eq.~\eqref{eq:app-source-risk-mismatch}.
\hfill\(\square\)

\paragraph{Why sampled-path loss must also be controlled.}
The full-path loss alone cannot yield a uniformly vanishing bound on
pre-existing path mismatch. Consider a source distribution concentrated on one
example and \(K\geq2\). Let \(u\) be the uniform categorical distribution,
choose a simplex vertex \(e_j\neq\pi_y\), and take
\(\delta_n\downarrow0\). The strictly positive distributions
\begin{equation}
q_n^a=(1-\delta_n)\pi_y+\delta_n u,
\qquad
q_{m,n}^p=(1-\delta_n)e_j+\delta_n u
\label{eq:app-counterexample}
\end{equation}
are softmax representable. They satisfy
\[
\begin{aligned}
D_{\mathrm{KL}}(\pi_y\|q_n^a)&\longrightarrow0,\\
\lVert q_{m,n}^p-q_n^a\rVert_1
&\longrightarrow\lVert e_j-\pi_y\rVert_1>0.
\end{aligned}
\]
Thus control of \(R_a^s\) alone admits sampled-path predictions whose mismatch stays bounded away from zero. For categorical cross-entropy,
\[
\operatorname{CE}(\pi_y,q_m^p)
=H(\pi_y)+D_{\mathrm{KL}}(\pi_y\|q_m^p),
\]
so supervised sampled-path optimization directly optimizes the term defining \(R_p^s\). The restored full path supplies the separately evaluated \(R_a^s\) term in the certificate.

\subsection{Proof of the Source-Preparation Bound}

For the same mask on \(x\) and \(Tx\), define the differential response to the target shift by
\[
\Delta_m^T(x):=
\left[q_m^p(Tx)-q_m^p(x)\right]
-\left[q^a(Tx)-q^a(x)\right].
\]
The residual decomposition is exact:
\begin{align}
b_m(x)+\Delta_m^T(x)
&=q_m^p(x)-q^a(x)
+q_m^p(Tx)-q_m^p(x)\notag\\
&\quad-q^a(Tx)+q^a(x)\notag\\
&=q_m^p(Tx)-q^a(Tx).
\label{eq:app-residual-decomposition}
\end{align}
Substitution into Eq.~\eqref{eq:app-parameter-gradient} gives
\begin{equation}
\begin{aligned}
g_F
&=g_{\mathrm{pre}}+g_{\mathrm{shift}},\\
g_{\mathrm{pre}}
&:={J_m^p(Tx)}^\top b_m(x),\\
g_{\mathrm{shift}}
&:={J_m^p(Tx)}^\top\Delta_m^T(x).
\end{aligned}
\label{eq:app-gradient-decomposition}
\end{equation}

Assume the bounded probe sensitivity from
Theorem~\ref{thm:source-prepared-alignment} in the main paper,
\[
\lVert{J_m^p(Tx)}^\top\rVert_{1\rightarrow2}\leq C
\quad\text{almost surely}.
\]
By the definition in Eq.~\eqref{eq:app-operator-norm},
\begin{align}
\lVert g_{\mathrm{pre}}\rVert_2
&=\lVert{J_m^p(Tx)}^\top b_m(x)\rVert_2\notag\\
&\leq
\lVert{J_m^p(Tx)}^\top\rVert_{1\rightarrow2}
\lVert b_m(x)\rVert_1\notag\\
&\leq C\lVert b_m(x)\rVert_1.
\end{align}
Proposition~\ref{prop:app-source-risk-mismatch} therefore implies
\begin{equation}
\mathbb E\lVert g_{\mathrm{pre}}\rVert_2
\leq
C\!\left(\sqrt{2R_a^s}+\sqrt{2R_p^s}\right)
=:\epsilon.
\label{eq:app-pre-expected-norm}
\end{equation}
Convexity of the Euclidean norm, equivalently Jensen's inequality, further gives
\begin{equation}
\lVert\mathbb E[g_{\mathrm{pre}}]\rVert_2
\leq\mathbb E\lVert g_{\mathrm{pre}}\rVert_2
\leq\epsilon.
\label{eq:app-mean-pre-bound}
\end{equation}

Taking expectations in Eq.~\eqref{eq:app-gradient-decomposition} and using bilinearity,
\begin{align}
\left\langle g_T,\mathbb E[g_F]\right\rangle
&=
\left\langle g_T,\mathbb E[g_{\mathrm{shift}}]\right\rangle
+\left\langle g_T,\mathbb E[g_{\mathrm{pre}}]\right\rangle\notag\\
&\geq
\left\langle g_T,\mathbb E[g_{\mathrm{shift}}]\right\rangle
-\lVert g_T\rVert_2
\lVert\mathbb E[g_{\mathrm{pre}}]\rVert_2\notag\\
&\geq
\left\langle g_T,\mathbb E[g_{\mathrm{shift}}]\right\rangle
-\lVert g_T\rVert_2\epsilon,
\label{eq:app-alignment-bound}
\end{align}
where the first inequality is Cauchy--Schwarz. For the finite-step analysis
below, define
\[
\gamma:=
\left\langle g_T,\mathbb E[g_{\mathrm{shift}}]\right\rangle
-\lVert g_T\rVert_2\epsilon.
\]
Equations~\eqref{eq:app-mean-pre-bound} and
\eqref{eq:app-alignment-bound} prove
Eq.~\eqref{eq:source-prepared-alignment} in the main paper. In particular,
\(\gamma>0\) implies
\(\langle g_T,\mathbb E[g_F]\rangle>0\), completing the proof of
Theorem~\ref{thm:source-prepared-alignment} in the main paper.
\hfill\(\square\)

\subsection{Exact Worst-Case Interpretation of the Alignment Bound}

Let \(\mu_{\mathrm{shift}}:=\mathbb E[g_{\mathrm{shift}}]\) and define the uncertainty set
\[
\mathcal U_\epsilon:=\{\delta:\lVert\delta\rVert_2\leq\epsilon\}.
\]
For every \(\delta\in\mathcal U_\epsilon\), Cauchy--Schwarz gives
\[
\langle g_T,\delta\rangle
\geq-\lVert g_T\rVert_2\lVert\delta\rVert_2
\geq-\lVert g_T\rVert_2\epsilon.
\]
Therefore,
\begin{equation}
\inf_{\delta\in\mathcal U_\epsilon}
\left\langle g_T,\mu_{\mathrm{shift}}+\delta\right\rangle
\geq
\left\langle g_T,\mu_{\mathrm{shift}}\right\rangle
-\lVert g_T\rVert_2\epsilon.
\label{eq:app-robust-lower}
\end{equation}
When \(g_T\neq0\), equality is attained by
\[
\delta^\star=-\epsilon\frac{g_T}{\lVert g_T\rVert_2}.
\]
When \(g_T=0\), both sides of Eq.~\eqref{eq:app-robust-lower} equal zero. Hence, in all cases,
\begin{equation}
\inf_{\lVert\delta\rVert_2\leq\epsilon}
\left\langle g_T,\mathbb E[g_{\mathrm{shift}}]+\delta\right\rangle
=
\left\langle g_T,\mathbb E[g_{\mathrm{shift}}]\right\rangle
-\lVert g_T\rVert_2\epsilon
=\gamma.
\label{eq:app-robust-infimum}
\end{equation}
It follows that
\begin{equation}
\left\langle g_T,\mathbb E[g_{\mathrm{shift}}]\right\rangle
>
\lVert g_T\rVert_2\epsilon
\label{eq:app-robust-condition}
\end{equation}
is necessary and sufficient for positive alignment uniformly over every
perturbation in \(\mathcal U_\epsilon\).
Equation~\eqref{eq:app-mean-pre-bound} places the mean pre-existing component
\(\mathbb E[g_{\mathrm{pre}}]\) inside this set, giving the robust interpretation
of the bound. The equality is exact for the Euclidean-ball relaxation
$\mathcal U_\epsilon$; the set of pre-existing components realizable by a
particular model may be a strict subset, so $\gamma$ is generally a
conservative certificate.

\subsection{Finite-Step Improvement under Random Path Sampling}

For a fixed realized direction \(g_F\), differentiability of \(R_T\) gives
\[
\left.\frac{\mathrm d}{\mathrm d\eta}
R_T(\Omega-\eta g_F)\right|_{\eta=0}
=-\langle g_T,g_F\rangle.
\]
Thus positive inner product is necessary and sufficient for the realized FATE
step to agree with the supervised optimization direction to first order.
Assume a deterministic constant $L>0$ makes \(R_T\) \(L\)-smooth on the
segment from \(\Omega\) to \(\Omega-\eta g_F\) for almost every realized
$g_F$. The descent lemma then gives
\begin{equation}
R_T(\Omega-\eta g_F)
\leq R_T(\Omega)-\eta\langle g_T,g_F\rangle
+\frac{L\eta^2}{2}\lVert g_F\rVert_2^2.
\label{eq:app-realized-descent}
\end{equation}
For a one-step stochastic update with \((x,y,m)\) drawn from the joint law in the formal setup, take expectations in Eq.~\eqref{eq:app-realized-descent}:
\begin{align}
\mathbb E R_T(\Omega-\eta g_F)
&\leq R_T(\Omega)
-\eta\left\langle g_T,\mathbb E[g_F]\right\rangle\notag\\
&\quad+\frac{L\eta^2}{2}
\mathbb E\lVert g_F\rVert_2^2.
\label{eq:app-expected-descent}
\end{align}
With \(M_F:=\mathbb E\lVert g_F\rVert_2^2<\infty\), Eq.~\eqref{eq:app-alignment-bound} yields
\begin{equation}
\mathbb E R_T(\Omega-\eta g_F)
\leq R_T(\Omega)-\eta\gamma+\frac{L\eta^2}{2}M_F.
\label{eq:app-gamma-descent}
\end{equation}
If \(\gamma>0\), then \(M_F>0\), and the right-hand side is strictly below
\(R_T(\Omega)\) under the following finite-step condition:
\begin{equation}
0<\eta<\frac{2\gamma}{L M_F}
\quad\Longrightarrow\quad
\mathbb E R_T(\Omega-\eta g_F)<R_T(\Omega).
\label{eq:app-expected-finite-step-descent}
\end{equation}
Under these conditions, one gradient step \(-\eta g_F\) reduces the expected
target risk. The expectation in Eq.~\eqref{eq:app-expected-finite-step-descent}
averages over examples and masks. For each example, one sampled path gives a
Monte Carlo estimate of the gradient averaged over masks.
Figure~\ref{fig:stochastic-interfaces}(c) reports the results of online
adaptation with momentum SGD, which uses \(v_{t+1}=\mu v_t+g_{F,t}\).

\subsection{Applicability of the Categorical Analysis}

\paragraph{Gradient routing and full-path transfer.}
The stop-gradient in Eq.~\eqref{eq:app-fate-objective} makes the probe the direct differentiation path, producing Eq.~\eqref{eq:app-parameter-gradient}. A nonzero residual yields a nonzero update whenever it is not in the null space of \({J_m^p(Tx)}^\top\). For \(\Omega^+=\Omega-\eta g_F\), a subsequent full-path distribution on \(x'\) changes as
\begin{equation}
q^a(x';\Omega^+)-q^a(x';\Omega)
=-\eta J_\Omega^{a,q}(x')g_F+o(\eta).
\label{eq:app-full-path-transfer}
\end{equation}
Shared online parameters supply this transfer channel; the full-path Jacobian determines its first-order action. With multiple categorical units, FATE averages their gradients before applying the update.

\paragraph{Structured-output instantiations.}
For a general differentiable probability mapping \(q^p=\pi_{\mathcal T}(s^p)\), the probe-routed gradient is
\[
\nabla_\Omega\mathcal L_F
=
{J_\Omega^{q^p}}^\top
\nabla_{q^p}D_{\mathrm{KL}}
\!\left(\operatorname{sg}(q^a)\|q^p\right).
\]
The exact residual identity in Eq.~\eqref{eq:app-logit-gradient} and the source-risk certificate apply to categorical softmax units trained against \(\pi_y\), including label-smoothed classification. For segmentation, we use a one-hot anchor. At a source pixel classified correctly by the full path, the anchor is \(e_y\), so
\[
\lVert q^p-e_y\rVert_1
=2(1-q_y^p)
\leq2[-\log q_y^p],
\]
where \(-\log q_y^p\) is the sampled-path cross-entropy at that pixel.

For detection, Eq.~\eqref{eq:app-logit-gradient} applies to the foreground
softmax at each selected location, while source training uses sigmoid focal
loss. For depth estimation, the model learns from scalar depth targets and
compares distributions over depth bins at test time.
Table~\ref{tab:main-results} reports results for both readouts.

\paragraph{Fixed-checkpoint and diagnostic scope.}
The theorem bounds the mean pre-existing gradient component at a fixed
checkpoint when \(Tx\) preserves the label of \(x\). For a given sensitivity
bound $C$ and shift-responsive term, smaller source risks tighten the adverse
radius $\epsilon$. Both $C$ and $\mathbb E[g_{\mathrm{shift}}]$ can vary
across checkpoints. We therefore measure gradient alignment separately at
each checkpoint. Positive alignment still depends on the shift-responsive
component, and finite-step improvement further requires the conditions in
Eq.~\eqref{eq:app-expected-finite-step-descent}.

Figure~\ref{fig:stochastic-interfaces}(b) shows the results for DINOv3-B/16
on ImageNet-C with Gaussian noise at severity 5. At each fixed checkpoint,
we compute the cosine between the FATE gradient and the supervised target
gradient for each batch and average these cosines across batches.
Equation~\eqref{eq:app-alignment-bound} uses the inner product of $g_T$ and
the expected FATE gradient $\mathbb E[g_F]$.

\section{Detailed Per-Domain Results}
\label{app:detailed-results}

Tables~\ref{tab:detail-cls-dinov3_vitb16}--\ref{tab:detail-det-ibot_vitb16} break down the multi-domain results of Tables~\ref{tab:main-results} and~\ref{tab:challenging-streams}. Appendix~\ref{app:implementation} specifies sample counts, masks, ordering, and resets. ImageNet-R, ImageNet-A, and WildDash2 each have one evaluation domain. The mixed-shift experiment interleaves all corruptions into one stream. We report these four aggregates in the main text.

We average domain metrics with equal weights, including AP for the six COCO-O domains. Higher top-1 accuracy, mIoU, and AP are better. Lower AbsRel is better. Bold and underlining mark the best and second-best results before rounding. Exact ties share a rank.

NoAd., Hybr., and F+W denote NoAdapt, Hybrid-TTA, and FATE+WHW. The 15 corruption columns list Gaussian noise, shot noise, impulse noise, defocus blur, glass blur, motion blur, zoom blur, snow, frost, fog, brightness, contrast, elastic transformation, pixelation, and JPEG compression in that order. The depth tables abbreviate color quantization and brightness as Color quant. and Bright.

\begin{table*}[t]
\centering
{\footnotesize
\renewcommand{\arraystretch}{1.25}
\setlength{\tabcolsep}{2.8pt}
\begin{tabular}{@{}lcccccccccccccccc@{}}
\toprule
Method & Gau. & Sho. & Imp. & Def. & Gls. & Mot. & Zoo. & Sno. & Fro. & Fog & Bri. & Con. & Ela. & Pix. & JPG & Avg. \\
\midrule
NoAd. & 35.59 & 37.52 & 40.93 & 41.73 & 33.76 & 56.53 & 50.71 & 64.61 & 58.61 & 59.67 & 79.52 & 49.50 & 43.92 & 66.56 & 66.61 & 52.39 \\
Tent & 40.38 & 44.36 & 57.71 & 60.57 & 59.83 & 68.25 & 68.29 & 72.96 & 17.81 & 74.84 & 81.61 & 71.90 & 72.43 & 75.40 & 73.14 & 62.63 \\
EATA & 56.34 & 58.61 & 59.79 & \textbf{62.20} & \textbf{62.30} & \underline{69.46} & \underline{69.81} & 73.95 & 70.13 & 75.74 & \underline{82.03} & \textbf{72.65} & 73.60 & 76.30 & \underline{74.20} & 69.14 \\
SAR & \textbf{56.88} & \underline{58.94} & \underline{59.92} & \underline{61.81} & 61.83 & \textbf{69.76} & \textbf{70.18} & \underline{74.01} & \underline{70.23} & \underline{75.85} & 81.55 & \underline{72.28} & \underline{74.13} & \underline{76.62} & 73.90 & \underline{69.19} \\
SPA & 52.00 & 54.50 & 54.74 & 52.67 & 50.33 & 61.74 & 62.48 & 69.56 & 64.80 & 72.67 & 79.69 & 68.70 & 68.11 & 70.99 & 70.66 & 63.57 \\
FATE & \underline{56.76} & \textbf{59.17} & \textbf{59.98} & 60.48 & \underline{61.84} & 69.11 & 69.65 & \textbf{74.01} & \textbf{70.41} & \textbf{76.23} & \textbf{82.23} & 71.95 & \textbf{74.43} & \textbf{77.13} & \textbf{74.58} & \textbf{69.20} \\
\bottomrule
\end{tabular}
}
\caption{Per-corruption ImageNet-C top-1 accuracy (\%) with DINOv3.}
\label{tab:detail-cls-dinov3_vitb16}
\end{table*}
\begin{table*}[t]
\centering
{\footnotesize
\renewcommand{\arraystretch}{1.25}
\setlength{\tabcolsep}{2.8pt}
\begin{tabular}{@{}lcccccccccccccccc@{}}
\toprule
Method & Gau. & Sho. & Imp. & Def. & Gls. & Mot. & Zoo. & Sno. & Fro. & Fog & Bri. & Con. & Ela. & Pix. & JPG & Avg. \\
\midrule
NoAd. & 28.41 & 28.11 & 32.59 & 42.80 & 32.66 & 52.48 & 46.96 & 59.28 & 55.09 & 56.20 & 78.97 & 41.57 & 39.71 & 68.16 & 69.10 & 48.81 \\
Tent & 16.33 & 19.74 & 26.82 & \underline{56.60} & \underline{53.39} & 60.59 & 55.69 & 8.44 & 10.40 & 69.15 & 79.75 & \underline{64.81} & 53.06 & 73.79 & 72.14 & 48.05 \\
EATA & 9.40 & 8.37 & \underline{43.11} & 55.77 & 50.39 & 2.23 & 4.64 & 3.94 & \underline{60.78} & 66.73 & 6.67 & 8.45 & 58.85 & 72.94 & 71.52 & 34.92 \\
SAR & 35.76 & 38.78 & 41.46 & 56.28 & 51.28 & \underline{62.25} & \underline{58.76} & 46.38 & 35.68 & \underline{71.58} & 79.89 & 60.08 & \underline{68.71} & \underline{74.79} & \underline{72.79} & 56.97 \\
SPA & \underline{37.69} & \underline{39.13} & 41.84 & 46.10 & 44.78 & 57.25 & 55.73 & \underline{63.79} & 60.68 & 66.36 & \underline{80.35} & 58.85 & 59.27 & 73.59 & 72.04 & \underline{57.16} \\
FATE & \textbf{48.60} & \textbf{50.93} & \textbf{52.71} & \textbf{61.06} & \textbf{59.42} & \textbf{66.26} & \textbf{66.21} & \textbf{71.65} & \textbf{67.40} & \textbf{74.45} & \textbf{81.50} & \textbf{69.79} & \textbf{71.69} & \textbf{77.46} & \textbf{74.82} & \textbf{66.26} \\
\bottomrule
\end{tabular}
}
\caption{Per-corruption ImageNet-C top-1 accuracy (\%) with DINOv2.}
\label{tab:detail-cls-dinov2_vitb14}
\end{table*}
\begin{table*}[t]
\centering
{\footnotesize
\renewcommand{\arraystretch}{1.25}
\setlength{\tabcolsep}{2.8pt}
\begin{tabular}{@{}lcccccccccccccccc@{}}
\toprule
Method & Gau. & Sho. & Imp. & Def. & Gls. & Mot. & Zoo. & Sno. & Fro. & Fog & Bri. & Con. & Ela. & Pix. & JPG & Avg. \\
\midrule
NoAd. & 42.83 & 45.00 & 45.83 & 41.27 & 31.99 & 47.14 & 40.38 & 51.82 & 49.97 & 43.82 & 76.82 & 30.95 & 44.10 & 64.46 & 64.43 & 48.05 \\
Tent & 55.43 & 57.25 & 56.89 & 54.97 & 57.60 & 63.11 & 12.85 & 3.00 & 4.98 & 67.79 & 79.38 & 66.24 & 69.61 & 73.74 & 72.23 & 53.01 \\
EATA & 54.27 & 56.33 & 56.39 & 54.46 & 57.47 & \underline{63.69} & \underline{62.84} & 68.24 & 62.82 & \underline{69.70} & \underline{79.87} & 61.32 & \textbf{71.82} & \underline{75.01} & \underline{72.92} & \underline{64.48} \\
SAR & 56.67 & 58.55 & 58.08 & \underline{56.56} & \underline{57.91} & 63.32 & 46.86 & 67.14 & 63.27 & 68.48 & 79.24 & \underline{66.35} & 69.21 & 73.28 & 72.11 & 63.80 \\
SPA & \underline{58.34} & \underline{60.14} & \underline{59.61} & 51.50 & 57.15 & 62.49 & 60.33 & \underline{68.27} & \underline{64.04} & 64.98 & 69.80 & 63.51 & 70.23 & 73.86 & 66.25 & 63.37 \\
FATE & \textbf{59.99} & \textbf{62.03} & \textbf{61.22} & \textbf{58.80} & \textbf{60.62} & \textbf{66.07} & \textbf{64.00} & \textbf{69.41} & \textbf{65.21} & \textbf{70.90} & \textbf{80.48} & \textbf{68.32} & \underline{71.68} & \textbf{75.80} & \textbf{73.84} & \textbf{67.22} \\
\bottomrule
\end{tabular}
}
\caption{Per-corruption ImageNet-C top-1 accuracy (\%) with BEiT.}
\label{tab:detail-cls-beit_base_patch16}
\end{table*}
\begin{table*}[t]
\centering
{\footnotesize
\renewcommand{\arraystretch}{1.25}
\setlength{\tabcolsep}{2.8pt}
\begin{tabular}{@{}lcccccccccccccccc@{}}
\toprule
Method & Gau. & Sho. & Imp. & Def. & Gls. & Mot. & Zoo. & Sno. & Fro. & Fog & Bri. & Con. & Ela. & Pix. & JPG & Avg. \\
\midrule
NoAd. & 25.89 & 28.47 & 28.03 & 35.11 & 28.83 & 42.98 & 38.61 & 41.65 & 43.53 & 37.70 & 72.75 & 13.83 & 43.58 & 56.40 & 60.56 & 39.86 \\
Tent & 18.73 & 26.71 & 37.41 & 52.85 & 12.35 & 58.58 & 57.32 & 6.16 & 2.69 & 62.80 & \underline{75.79} & 53.35 & 10.17 & \underline{69.90} & \underline{68.29} & 40.87 \\
EATA & \underline{49.18} & \underline{51.38} & \underline{50.62} & \textbf{54.77} & \textbf{53.74} & \underline{58.75} & \textbf{58.85} & 59.93 & \textbf{56.52} & 61.95 & 75.63 & \underline{56.76} & \textbf{64.17} & 69.46 & 68.23 & \underline{59.33} \\
SAR & 44.62 & 47.42 & 49.94 & 53.01 & \underline{53.51} & 58.45 & \underline{58.74} & \textbf{60.60} & 30.15 & \textbf{64.24} & 75.64 & 55.31 & 53.52 & 69.86 & \textbf{68.42} & 56.23 \\
SPA & 43.66 & 46.19 & 45.72 & 39.36 & 41.08 & 52.94 & 47.41 & 49.69 & 51.50 & 56.44 & 74.88 & 48.07 & 58.03 & 66.99 & 63.96 & 52.40 \\
FATE & \textbf{50.46} & \textbf{52.47} & \textbf{52.07} & \underline{53.88} & 51.53 & \textbf{59.74} & 58.00 & \underline{60.59} & \underline{56.10} & \underline{63.06} & \textbf{76.16} & \textbf{58.87} & \underline{62.67} & \textbf{70.12} & 67.61 & \textbf{59.56} \\
\bottomrule
\end{tabular}
}
\caption{Per-corruption ImageNet-C top-1 accuracy (\%) with iBOT.}
\label{tab:detail-cls-ibot_vitb16}
\end{table*}
\begin{table*}[t]
\centering
{\footnotesize
\renewcommand{\arraystretch}{1.35}
\setlength{\tabcolsep}{2.8pt}
\begin{tabular}{@{}lcccccccccccccccc@{}}
\toprule
\multicolumn{17}{c}{\itshape Label shift} \\
Method & Gau. & Sho. & Imp. & Def. & Gls. & Mot. & Zoo. & Sno. & Fro. & Fog & Bri. & Con. & Ela. & Pix. & JPG & Avg. \\
\midrule
NoAd. & 35.59 & 37.52 & 40.93 & 41.73 & 33.76 & 56.53 & 50.71 & 64.61 & 58.61 & 59.67 & 79.52 & 49.50 & 43.92 & 66.56 & 66.61 & 52.39 \\
Tent & 10.42 & 11.63 & 15.56 & \underline{59.10} & 58.56 & \underline{67.23} & 66.72 & \underline{72.38} & 17.83 & \underline{74.28} & \underline{81.37} & \underline{71.06} & 70.88 & 74.50 & 72.53 & 54.94 \\
EATA & 12.59 & 30.36 & 36.53 & 30.47 & 37.47 & 49.89 & 49.80 & 59.46 & 54.85 & 65.51 & 78.92 & 3.99 & 44.34 & 64.17 & 61.86 & 45.35 \\
SAR & \textbf{54.88} & \textbf{57.33} & \textbf{58.09} & \textbf{60.61} & \textbf{59.93} & \textbf{67.78} & \underline{67.36} & \textbf{72.67} & \underline{68.12} & 74.08 & 81.08 & \textbf{71.53} & \underline{71.24} & \underline{74.89} & \underline{72.72} & \textbf{67.49} \\
FATE & \underline{53.53} & \underline{55.55} & \underline{56.60} & 58.22 & \underline{59.69} & 67.00 & \textbf{67.88} & 72.32 & \textbf{68.23} & \textbf{74.77} & \textbf{81.40} & 69.77 & \textbf{73.19} & \textbf{75.97} & \textbf{73.04} & \underline{67.14} \\
\bottomrule
\end{tabular}

\vspace{4.0em}

\setlength{\tabcolsep}{2.8pt}
\begin{tabular}{@{}lcccccccccccccccc@{}}
\toprule
\multicolumn{17}{c}{\itshape Continual domain blocks} \\
Method & Gau. & Sho. & Imp. & Def. & Gls. & Mot. & Zoo. & Sno. & Fro. & Fog & Bri. & Con. & Ela. & Pix. & JPG & Avg. \\
\midrule
NoAd. & 35.59 & 37.52 & 40.93 & 41.73 & 33.76 & 56.53 & 50.71 & 64.61 & 58.61 & 59.67 & 79.52 & 49.50 & 43.92 & 66.56 & 66.61 & 52.39 \\
Tent & 29.15 & 0.12 & 0.10 & 0.22 & 0.10 & 0.10 & 0.10 & 0.10 & 0.10 & 0.10 & 0.10 & 0.10 & 0.10 & 0.10 & 0.10 & 2.05 \\
EATA & \underline{56.65} & \underline{60.99} & \underline{62.04} & \textbf{59.33} & \textbf{61.97} & \textbf{68.21} & \textbf{69.75} & \textbf{73.02} & \textbf{70.30} & \textbf{75.69} & \textbf{81.63} & \textbf{72.59} & \textbf{73.16} & \underline{75.84} & \textbf{74.19} & \textbf{69.02} \\
SAR & 56.34 & 57.00 & 60.34 & \underline{57.99} & 60.09 & \underline{67.80} & 68.22 & 71.10 & 67.64 & 73.09 & 80.42 & 68.61 & 72.45 & 75.80 & 73.56 & 67.36 \\
FATE & \textbf{56.75} & \textbf{61.16} & \textbf{62.33} & 55.37 & \underline{61.66} & 67.58 & \underline{69.75} & \underline{72.54} & \underline{69.94} & \underline{75.64} & \underline{81.50} & \underline{72.03} & \underline{72.84} & \textbf{76.20} & \underline{73.84} & \underline{68.61} \\
\bottomrule
\end{tabular}

\vspace{4.0em}

\setlength{\tabcolsep}{2.8pt}
\begin{tabular}{@{}lcccccccccccccccc@{}}
\toprule
\multicolumn{17}{c}{\itshape Batch size 1} \\
Method & Gau. & Sho. & Imp. & Def. & Gls. & Mot. & Zoo. & Sno. & Fro. & Fog & Bri. & Con. & Ela. & Pix. & JPG & Avg. \\
\midrule
NoAd. & 35.59 & 37.52 & 40.93 & 41.73 & 33.76 & 56.53 & 50.71 & 64.61 & 58.61 & 59.67 & 79.52 & 49.50 & 43.92 & 66.56 & 66.61 & 52.39 \\
Tent & 53.06 & 55.49 & 56.80 & 59.80 & 57.95 & 67.18 & 66.18 & 71.86 & 25.36 & \underline{73.75} & 81.37 & \underline{71.04} & 69.97 & 74.18 & 72.33 & 63.75 \\
EATA & 52.71 & 55.23 & 56.56 & \underline{60.01} & \underline{58.79} & 66.54 & 64.99 & 71.60 & 67.42 & 73.33 & \underline{81.47} & 70.98 & 68.31 & 74.12 & \underline{72.42} & 66.30 \\
SAR & \underline{54.31} & \underline{56.38} & \underline{57.86} & 59.77 & 58.28 & \underline{67.33} & \underline{66.48} & \underline{72.31} & \underline{68.04} & 73.69 & 81.11 & 70.83 & \underline{70.18} & \underline{74.25} & 72.41 & \underline{66.88} \\
FATE & \textbf{56.85} & \textbf{59.10} & \textbf{60.13} & \textbf{60.96} & \textbf{62.40} & \textbf{69.33} & \textbf{69.68} & \textbf{74.11} & \textbf{70.69} & \textbf{76.33} & \textbf{82.23} & \textbf{72.58} & \textbf{74.53} & \textbf{77.22} & \textbf{74.58} & \textbf{69.38} \\
\bottomrule
\end{tabular}
}
\caption{Detailed top-1 accuracy (\%) for the decomposable challenging ImageNet-C streams with DINOv3.}
\label{tab:detail-challenging-streams}
\end{table*}

\begin{table*}[t]
\centering
{\footnotesize
\renewcommand{\arraystretch}{1.25}
\setlength{\tabcolsep}{10.0pt}
\begin{tabular}{@{}lccccc@{}}
\toprule
\multicolumn{6}{c}{\itshape ACDC} \\
Method & Fog & Night & Rain & Snow & Mean \\
\midrule
NoAd. & 73.58 & 44.72 & 66.02 & 64.48 & 62.20 \\
Tent & \underline{74.00} & 45.55 & 67.38 & \underline{65.55} & 63.12 \\
EATA & 73.58 & 44.72 & 66.02 & 64.48 & 62.20 \\
SAR & 73.71 & 45.52 & \underline{67.75} & 65.17 & 63.04 \\
SPA & \textbf{75.03} & \underline{47.13} & \textbf{67.99} & 64.89 & \textbf{63.76} \\
Hybr. & 71.34 & 42.13 & 66.89 & 64.48 & 61.21 \\
FATE & 74.00 & \textbf{47.23} & 67.32 & \textbf{66.04} & \underline{63.65} \\
\bottomrule
\end{tabular}

\vspace{3.5em}

\setlength{\tabcolsep}{2.8pt}
\begin{tabular}{@{}lcccccccccccccccc@{}}
\toprule
\multicolumn{17}{c}{\itshape Cityscapes-C, severity 5} \\
Method & Gau. & Sho. & Imp. & Def. & Gls. & Mot. & Zoo. & Sno. & Fro. & Fog & Bri. & Con. & Ela. & Pix. & JPG & Avg. \\
\midrule
NoAd. & 17.72 & 19.64 & 27.27 & 64.75 & 60.40 & 64.39 & 33.36 & 52.13 & 49.48 & 70.59 & 74.94 & 64.87 & 77.70 & 67.10 & 38.32 & 52.18 \\
Tent & 16.67 & 15.80 & 17.49 & 65.12 & 61.90 & 64.92 & 34.50 & 53.03 & 49.63 & 70.88 & 75.47 & 66.27 & 77.77 & 70.44 & 42.98 & 52.19 \\
EATA & 17.91 & 19.94 & 27.40 & 64.75 & 60.43 & 64.39 & 33.37 & 52.16 & 49.50 & 70.59 & 74.94 & 64.86 & 77.70 & 67.15 & 38.36 & 52.23 \\
SAR & 17.58 & 19.67 & 27.13 & 65.51 & 62.96 & 64.92 & 35.92 & 54.46 & 50.32 & 71.00 & 75.70 & 67.51 & 77.77 & 71.46 & 41.64 & 53.57 \\
SPA & 22.61 & 32.14 & 17.07 & \underline{65.90} & \underline{65.14} & \underline{65.90} & 37.07 & 56.04 & 50.50 & 71.59 & \textbf{76.50} & 66.83 & \textbf{77.95} & \underline{72.62} & 22.33 & 53.35 \\
Hybr. & \underline{31.59} & \underline{40.32} & \underline{37.61} & 64.07 & 63.90 & 64.92 & \underline{38.08} & \underline{57.61} & \textbf{53.31} & \underline{72.08} & 76.20 & \underline{68.81} & 77.06 & 71.52 & \underline{48.13} & \underline{57.68} \\
FATE & \textbf{35.10} & \textbf{46.37} & \textbf{43.12} & \textbf{66.26} & \textbf{65.29} & \textbf{66.03} & \textbf{40.14} & \textbf{61.47} & \underline{53.09} & \textbf{72.69} & \underline{76.30} & \textbf{69.45} & \underline{77.79} & \textbf{73.45} & \textbf{54.97} & \textbf{60.10} \\
\bottomrule
\end{tabular}
}
\caption{Per-domain segmentation mIoU (\%) on ACDC and Cityscapes-C with DINOv3. Hybr. denotes Hybrid-TTA.}
\label{tab:detail-seg-dinov3_vitb16}
\end{table*}
\begin{table*}[t]
\centering
{\footnotesize
\renewcommand{\arraystretch}{1.25}
\setlength{\tabcolsep}{10.0pt}
\begin{tabular}{@{}lccccc@{}}
\toprule
\multicolumn{6}{c}{\itshape ACDC} \\
Method & Fog & Night & Rain & Snow & Mean \\
\midrule
NoAd. & 59.55 & 28.23 & 55.74 & 44.58 & 47.03 \\
Tent & 63.09 & 23.05 & 55.58 & \underline{45.51} & 46.81 \\
EATA & 59.55 & 28.38 & 55.74 & 44.63 & 47.08 \\
SAR & \underline{64.25} & 12.72 & 47.02 & 23.32 & 36.83 \\
SPA & \textbf{66.69} & 30.38 & \underline{56.53} & 44.33 & \underline{49.48} \\
Hybr. & 61.87 & \textbf{33.44} & 55.16 & 44.22 & 48.68 \\
FATE & 64.01 & \underline{31.30} & \textbf{58.97} & \textbf{52.76} & \textbf{51.76} \\
\bottomrule
\end{tabular}

\vspace{3.5em}

\setlength{\tabcolsep}{2.8pt}
\begin{tabular}{@{}lcccccccccccccccc@{}}
\toprule
\multicolumn{17}{c}{\itshape Cityscapes-C, severity 5} \\
Method & Gau. & Sho. & Imp. & Def. & Gls. & Mot. & Zoo. & Sno. & Fro. & Fog & Bri. & Con. & Ela. & Pix. & JPG & Avg. \\
\midrule
NoAd. & \textbf{0.91} & \textbf{0.91} & \underline{0.91} & 58.07 & 55.09 & 58.54 & 27.85 & \underline{23.56} & 28.89 & 58.71 & 65.15 & 35.05 & 76.80 & 61.71 & 30.09 & 38.82 \\
Tent & 0.91 & \underline{0.91} & 0.91 & 59.95 & 57.86 & 58.16 & 29.14 & 14.01 & 25.01 & 57.96 & \underline{68.59} & 29.17 & 75.98 & 65.33 & 19.48 & 37.56 \\
EATA & \underline{0.91} & \textbf{0.91} & \textbf{0.91} & 58.11 & 55.68 & 58.78 & 27.99 & \textbf{24.69} & \underline{29.49} & \underline{59.12} & 65.24 & 37.92 & \underline{76.80} & 61.57 & \underline{30.23} & 39.22 \\
SAR & 0.91 & \underline{0.91} & 0.91 & 52.57 & 50.69 & 49.69 & 27.39 & 7.24 & 17.78 & 51.05 & 61.15 & 23.79 & 68.53 & 57.15 & 13.07 & 32.19 \\
SPA & 0.91 & \underline{0.91} & 0.91 & \underline{60.13} & \textbf{61.33} & \textbf{60.69} & \textbf{31.75} & 20.74 & \textbf{30.88} & 58.90 & \textbf{72.04} & \underline{49.76} & 75.35 & \textbf{72.19} & 13.32 & \textbf{40.65} \\
Hybr. & 0.91 & \underline{0.91} & 0.91 & 57.49 & 57.27 & 58.64 & 26.36 & 19.07 & 27.75 & 58.29 & 67.20 & 18.91 & 74.16 & 65.76 & 25.43 & 37.27 \\
FATE & 0.91 & \textbf{0.91} & 0.91 & \textbf{60.63} & \underline{59.08} & \underline{59.69} & \underline{30.04} & 12.67 & 15.13 & \textbf{62.91} & 67.91 & \textbf{56.28} & \textbf{76.86} & \underline{66.27} & \textbf{34.22} & \underline{40.30} \\
\bottomrule
\end{tabular}
}
\caption{Per-domain segmentation mIoU (\%) on ACDC and Cityscapes-C with DINOv2. Hybr. denotes Hybrid-TTA.}
\label{tab:detail-seg-dinov2_vitb14}
\end{table*}
\begin{table*}[t]
\centering
{\footnotesize
\renewcommand{\arraystretch}{1.25}
\setlength{\tabcolsep}{10.0pt}
\begin{tabular}{@{}lccccc@{}}
\toprule
\multicolumn{6}{c}{\itshape ACDC} \\
Method & Fog & Night & Rain & Snow & Mean \\
\midrule
NoAd. & 64.92 & 33.29 & 60.17 & 52.24 & 52.66 \\
Tent & 66.20 & 30.34 & 51.53 & 52.43 & 50.13 \\
EATA & 64.91 & 33.29 & 60.17 & 52.24 & 52.66 \\
SAR & 64.86 & 16.76 & 41.33 & 46.46 & 42.35 \\
SPA & 51.72 & 32.24 & 60.36 & 34.52 & 44.71 \\
Hybr. & \textbf{71.63} & \textbf{40.40} & \textbf{64.65} & \textbf{63.75} & \textbf{60.11} \\
FATE & \underline{69.19} & \underline{36.66} & \underline{64.49} & \underline{60.83} & \underline{57.79} \\
\bottomrule
\end{tabular}

\vspace{3.5em}

\setlength{\tabcolsep}{2.8pt}
\begin{tabular}{@{}lcccccccccccccccc@{}}
\toprule
\multicolumn{17}{c}{\itshape Cityscapes-C, severity 5} \\
Method & Gau. & Sho. & Imp. & Def. & Gls. & Mot. & Zoo. & Sno. & Fro. & Fog & Bri. & Con. & Ela. & Pix. & JPG & Avg. \\
\midrule
NoAd. & \underline{1.14} & \underline{1.15} & \underline{1.71} & 61.01 & 59.88 & 60.47 & 27.32 & 26.22 & 35.44 & 61.95 & 73.02 & 46.63 & 77.54 & 60.69 & 35.11 & 41.95 \\
Tent & 0.92 & 0.91 & 0.92 & 62.39 & 60.71 & 60.61 & 24.73 & 18.42 & 28.56 & 62.66 & 73.29 & 54.26 & 77.05 & 62.20 & 27.50 & 41.01 \\
EATA & \textbf{1.15} & \textbf{1.15} & \textbf{1.71} & 61.01 & 59.88 & 60.47 & 27.32 & 26.18 & 35.44 & 61.96 & 73.03 & 46.66 & 77.54 & 60.68 & 35.11 & 41.95 \\
SAR & 0.91 & 0.91 & 0.91 & 60.65 & 56.74 & 58.70 & 16.82 & 15.64 & 20.11 & 60.68 & 71.48 & 56.12 & 72.60 & 62.69 & 18.50 & 38.23 \\
SPA & 0.91 & 0.91 & 0.91 & 60.16 & \underline{62.59} & \underline{61.89} & 20.19 & 23.83 & 35.47 & 64.46 & \underline{74.57} & \underline{58.80} & 75.14 & \textbf{72.19} & 15.79 & 41.85 \\
Hybr. & 0.93 & 0.93 & 1.27 & \textbf{64.35} & \textbf{63.13} & \textbf{63.12} & \textbf{30.11} & \textbf{38.62} & \textbf{43.27} & \textbf{67.29} & \textbf{75.40} & 58.17 & \textbf{78.02} & 68.42 & \underline{42.00} & \textbf{46.34} \\
FATE & 0.92 & 0.91 & 0.91 & \underline{62.71} & 61.55 & 60.72 & \underline{29.24} & \underline{38.42} & \underline{39.91} & \underline{64.57} & 73.54 & \textbf{61.51} & \underline{77.57} & \underline{68.94} & \textbf{43.22} & \underline{45.64} \\
\bottomrule
\end{tabular}
}
\caption{Per-domain segmentation mIoU (\%) on ACDC and Cityscapes-C with BEiT. Hybr. denotes Hybrid-TTA.}
\label{tab:detail-seg-beit_base_patch16}
\end{table*}
\begin{table*}[t]
\centering
{\footnotesize
\renewcommand{\arraystretch}{1.25}
\setlength{\tabcolsep}{10.0pt}
\begin{tabular}{@{}lccccc@{}}
\toprule
\multicolumn{6}{c}{\itshape ACDC} \\
Method & Fog & Night & Rain & Snow & Mean \\
\midrule
NoAd. & 61.04 & 28.02 & 54.86 & 45.36 & 47.32 \\
Tent & 63.88 & 26.51 & 52.48 & 46.92 & 47.45 \\
EATA & 61.04 & 28.02 & 54.86 & 45.36 & 47.32 \\
SAR & 65.03 & 25.39 & 49.91 & 49.33 & 47.42 \\
SPA & \underline{65.84} & 23.28 & \underline{57.80} & 47.08 & 48.50 \\
Hybr. & \textbf{65.97} & \textbf{32.50} & \textbf{59.25} & \textbf{55.92} & \textbf{53.41} \\
FATE & 65.54 & \underline{29.25} & 57.64 & \underline{51.66} & \underline{51.02} \\
\bottomrule
\end{tabular}

\vspace{3.5em}

\setlength{\tabcolsep}{2.8pt}
\begin{tabular}{@{}lcccccccccccccccc@{}}
\toprule
\multicolumn{17}{c}{\itshape Cityscapes-C, severity 5} \\
Method & Gau. & Sho. & Imp. & Def. & Gls. & Mot. & Zoo. & Sno. & Fro. & Fog & Bri. & Con. & Ela. & Pix. & JPG & Avg. \\
\midrule
NoAd. & \underline{1.31} & \underline{1.11} & \underline{1.61} & 55.86 & 55.17 & 57.02 & 29.96 & 18.43 & 26.13 & 55.23 & 64.98 & 24.87 & 75.22 & 50.88 & 23.09 & 36.06 \\
Tent & 0.95 & 0.92 & 0.93 & \underline{57.73} & 53.36 & 55.68 & 30.08 & 14.27 & 20.05 & 51.98 & 66.27 & 25.66 & 74.17 & 51.64 & 18.45 & 34.81 \\
EATA & \textbf{1.31} & \textbf{1.11} & \textbf{1.61} & 55.86 & 55.17 & 57.02 & 29.96 & \underline{18.43} & 26.14 & 55.23 & 64.98 & 24.90 & 75.22 & 50.88 & 23.09 & 36.06 \\
SAR & 0.95 & 0.92 & 0.92 & 57.09 & 53.87 & 55.78 & 31.08 & 14.33 & 20.75 & 53.22 & 66.96 & 22.28 & 73.94 & 58.30 & 18.26 & 35.24 \\
SPA & 0.93 & 0.91 & 0.92 & 57.49 & \underline{57.03} & 56.65 & \underline{31.62} & 8.53 & 27.37 & \underline{57.45} & \textbf{70.72} & \underline{46.19} & 74.30 & \textbf{66.86} & 4.96 & 37.46 \\
Hybr. & 0.99 & 0.94 & 1.35 & \textbf{58.84} & \textbf{58.31} & \textbf{58.30} & \textbf{32.93} & \textbf{28.73} & \textbf{33.75} & \textbf{60.80} & \underline{69.60} & 38.11 & \textbf{75.48} & 58.47 & \textbf{27.27} & \textbf{40.26} \\
FATE & 0.99 & 0.94 & 0.95 & 57.48 & 55.74 & \underline{57.63} & 30.63 & 12.02 & \underline{28.73} & 56.96 & 66.60 & \textbf{46.54} & \underline{75.22} & \underline{59.27} & \underline{26.71} & \underline{38.43} \\
\bottomrule
\end{tabular}
}
\caption{Per-domain segmentation mIoU (\%) on ACDC and Cityscapes-C with iBOT. Hybr. denotes Hybrid-TTA.}
\label{tab:detail-seg-ibot_vitb16}
\end{table*}
\begin{table*}[t]
\centering
{\footnotesize
\renewcommand{\arraystretch}{1.30}
\setlength{\tabcolsep}{9.0pt}
\begin{tabular}{@{}lccccccc@{}}
\toprule
Domain & NoAd. & Tent & EATA & SAR & SPA & MIC & FATE \\
\midrule
\multicolumn{8}{c}{\itshape NYU-C (indoor), severity 5} \\
Contrast & 0.1994 & 0.1994 & 0.1994 & 0.1993 & 0.1946 & \underline{0.1914} & \textbf{0.1760} \\
Defocus & 0.1790 & 0.1791 & 0.1791 & 0.1789 & 0.1777 & \textbf{0.1690} & \underline{0.1719} \\
Glass & 0.1791 & 0.1789 & 0.1789 & 0.1788 & \underline{0.1778} & \textbf{0.1729} & 0.1792 \\
Motion & 0.1748 & 0.1746 & 0.1746 & \underline{0.1746} & 0.1748 & \textbf{0.1705} & 0.1773 \\
Zoom & 0.2080 & 0.2081 & 0.2081 & 0.2081 & 0.2076 & \underline{0.2065} & \textbf{0.2038} \\
Color quant. & 0.2206 & 0.2207 & 0.2207 & 0.2207 & 0.2207 & \underline{0.2201} & \textbf{0.2191} \\
\bottomrule
\end{tabular}
}
\caption{Per-corruption AbsRel on NYU-C and KITTI-C with DINOv3.}
\label{tab:detail-depth-dinov3_vitb16}
\end{table*}
\begin{table*}[t]
\centering
{\footnotesize
\renewcommand{\arraystretch}{1.30}
\setlength{\tabcolsep}{9.0pt}
\begin{tabular}{@{}lccccccc@{}}
\toprule
Domain & NoAd. & Tent & EATA & SAR & SPA & MIC & FATE \\
\midrule
\multicolumn{8}{c}{\itshape NYU-C (indoor), severity 5} \\
Contrast & 0.2492 & 0.2493 & 0.2492 & 0.2492 & 0.2492 & \underline{0.2359} & \textbf{0.2161} \\
Defocus & 0.2169 & \textbf{0.2169} & 0.2169 & \underline{0.2169} & 0.2170 & 0.2241 & 0.2283 \\
Glass & 0.3518 & \textbf{0.3517} & 0.3518 & \underline{0.3517} & 0.3518 & 0.3703 & 0.3682 \\
Motion & 0.1425 & 0.1425 & 0.1425 & 0.1425 & 0.1425 & \underline{0.1421} & \textbf{0.1407} \\
Zoom & 0.1979 & 0.1979 & 0.1979 & 0.1979 & 0.1979 & \underline{0.1967} & \textbf{0.1946} \\
Color quant. & 0.2480 & 0.2480 & 0.2480 & 0.2480 & 0.2480 & \textbf{0.2450} & \underline{0.2450} \\
\bottomrule
\end{tabular}
}
\caption{Per-corruption AbsRel on NYU-C and KITTI-C with DINOv2.}
\label{tab:detail-depth-dinov2_vitb14}
\end{table*}
\begin{table*}[t]
\centering
{\footnotesize
\renewcommand{\arraystretch}{1.30}
\setlength{\tabcolsep}{9.0pt}
\begin{tabular}{@{}lccccccc@{}}
\toprule
Domain & NoAd. & Tent & EATA & SAR & SPA & MIC & FATE \\
\midrule
\multicolumn{8}{c}{\itshape NYU-C (indoor), severity 5} \\
Contrast & 0.1547 & 0.1690 & 0.1552 & 0.1595 & 0.1547 & \underline{0.1526} & \textbf{0.1497} \\
Defocus & 0.3039 & \textbf{0.2591} & 0.3004 & \underline{0.2610} & 0.3039 & 0.3169 & 0.3073 \\
Glass & 0.3135 & \textbf{0.2825} & 0.3112 & \underline{0.2843} & 0.3135 & 0.3307 & 0.3198 \\
Motion & 0.1587 & 0.1650 & 0.1591 & 0.1645 & 0.1587 & \textbf{0.1582} & \underline{0.1583} \\
Zoom & 0.2490 & 0.2918 & 0.2525 & 0.2885 & \underline{0.2490} & 0.2500 & \textbf{0.2467} \\
Color quant. & 0.2040 & 0.2130 & 0.2046 & 0.2125 & \underline{0.2040} & 0.2049 & \textbf{0.2035} \\
\bottomrule
\end{tabular}
}
\caption{Per-corruption AbsRel on NYU-C and KITTI-C with BEiT.}
\label{tab:detail-depth-beit_base_patch16}
\end{table*}
\begin{table*}[t]
\centering
{\footnotesize
\renewcommand{\arraystretch}{1.30}
\setlength{\tabcolsep}{9.0pt}
\begin{tabular}{@{}lccccccc@{}}
\toprule
Domain & NoAd. & Tent & EATA & SAR & SPA & MIC & FATE \\
\midrule
\multicolumn{8}{c}{\itshape NYU-C (indoor), severity 5} \\
Contrast & 0.3081 & 0.3082 & 0.3081 & 0.3082 & \underline{0.3063} & 0.3063 & \textbf{0.2263} \\
Defocus & 0.2754 & \underline{0.2754} & 0.2754 & 0.2754 & 0.2764 & \textbf{0.2709} & 0.2953 \\
Glass & 0.3394 & \textbf{0.3394} & 0.3394 & \underline{0.3394} & 0.3415 & 0.3517 & 0.3872 \\
Motion & 0.1872 & 0.1872 & 0.1872 & 0.1872 & 0.1869 & \underline{0.1832} & \textbf{0.1784} \\
Zoom & 0.2397 & 0.2398 & 0.2397 & 0.2398 & 0.2389 & \underline{0.2302} & \textbf{0.2270} \\
Color quant. & 0.2598 & 0.2598 & 0.2598 & 0.2598 & 0.2593 & \underline{0.2547} & \textbf{0.2533} \\
\bottomrule
\end{tabular}
}
\caption{Per-corruption AbsRel on NYU-C and KITTI-C with iBOT.}
\label{tab:detail-depth-ibot_vitb16}
\end{table*}
\begin{table*}[t]
\centering
{\footnotesize
\renewcommand{\arraystretch}{1.32}
\setlength{\tabcolsep}{2.8pt}
\begin{tabular}{@{}lcccccccccccccccc@{}}
\toprule
\multicolumn{17}{c}{\itshape COCO-C, severity 5} \\
Method & Gau. & Sho. & Imp. & Def. & Gls. & Mot. & Zoo. & Sno. & Fro. & Fog & Bri. & Con. & Ela. & Pix. & JPG & Avg. \\
\midrule
NoAd. & 13.41 & 15.80 & 15.41 & \underline{18.76} & 16.41 & 18.01 & 6.59 & 32.26 & 34.63 & 44.38 & \underline{44.68} & 25.73 & 28.79 & 20.78 & 30.37 & 24.40 \\
Tent & 13.40 & 15.80 & 15.40 & 18.76 & 16.41 & 18.01 & 6.59 & 32.26 & 34.63 & 44.37 & 44.67 & 25.72 & 28.79 & 20.78 & 30.37 & 24.40 \\
EATA & 13.41 & 15.82 & 15.41 & 18.75 & 16.43 & 18.00 & 6.59 & 32.27 & 34.61 & 44.37 & 44.66 & 25.74 & 28.79 & 20.87 & 30.37 & 24.41 \\
SAR & 13.41 & 15.80 & 15.41 & \underline{18.76} & 16.41 & 18.01 & 6.59 & 32.26 & 34.63 & 44.38 & \underline{44.68} & 25.73 & 28.79 & 20.78 & 30.37 & 24.40 \\
SPA & 14.38 & 17.13 & 16.64 & \textbf{19.55} & 18.78 & 18.85 & 7.15 & 32.98 & \textbf{35.36} & \textbf{44.70} & \textbf{44.90} & 28.20 & 30.43 & 27.06 & 31.20 & 25.82 \\
WHW & \textbf{17.20} & 18.95 & 18.00 & 18.15 & 18.95 & \textbf{19.14} & \underline{7.77} & \underline{33.21} & 34.79 & 43.66 & 43.27 & \underline{34.65} & \textbf{33.60} & \textbf{33.13} & \underline{32.58} & \underline{27.14} \\
FATE & 16.77 & \textbf{19.86} & \textbf{19.26} & 18.46 & \underline{19.01} & 18.79 & 7.24 & 33.04 & \underline{35.07} & \underline{44.54} & 44.24 & 30.30 & 30.71 & 29.14 & 31.89 & 26.56 \\
F+W & \underline{16.90} & \underline{19.38} & \underline{19.13} & 18.12 & \textbf{19.08} & \underline{18.88} & \textbf{8.21} & \textbf{33.21} & 34.62 & 44.31 & 44.24 & \textbf{35.19} & \underline{33.01} & \underline{33.06} & \textbf{33.12} & \textbf{27.36} \\
\bottomrule
\end{tabular}

\vspace{3.0em}

\setlength{\tabcolsep}{7.0pt}
\begin{tabular}{@{}lccccccc@{}}
\toprule
\multicolumn{8}{c}{\itshape COCO-O} \\
Method & Cartoon & Handmade & Painting & Sketch & Tattoo & Weather & Mean \\
\midrule
NoAd. & 41.73 & 34.05 & 48.35 & 30.76 & 38.45 & \underline{47.56} & 40.15 \\
Tent & 41.72 & 34.05 & 48.34 & 30.78 & 38.46 & \textbf{47.58} & 40.15 \\
EATA & 41.73 & 34.03 & 48.29 & 30.76 & 38.45 & 47.55 & 40.13 \\
SAR & 41.73 & 34.05 & 48.35 & 30.76 & 38.45 & \underline{47.56} & 40.15 \\
SPA & \underline{42.55} & 34.44 & \underline{48.48} & 31.21 & \underline{38.76} & 47.49 & \underline{40.49} \\
WHW & 37.09 & \textbf{37.39} & 45.32 & 28.84 & 31.45 & 44.71 & 37.47 \\
FATE & \textbf{42.72} & 34.30 & \textbf{48.54} & \textbf{32.40} & \textbf{39.72} & 47.33 & \textbf{40.83} \\
F+W & 41.04 & \underline{35.82} & 46.85 & \underline{31.54} & 34.48 & 47.54 & 39.55 \\
\bottomrule
\end{tabular}

\vspace{3.0em}

\setlength{\tabcolsep}{2.8pt}
\begin{tabular}{@{}lcccccccccccccccc@{}}
\toprule
\multicolumn{17}{c}{\itshape Pascal-C, severity 5} \\
Method & Gau. & Sho. & Imp. & Def. & Gls. & Mot. & Zoo. & Sno. & Fro. & Fog & Bri. & Con. & Ela. & Pix. & JPG & Avg. \\
\midrule
NoAd. & 25.40 & 30.48 & 29.61 & 33.87 & 29.05 & 31.48 & 17.76 & 54.50 & 53.52 & \textbf{62.54} & \underline{62.76} & 44.78 & 44.90 & 27.97 & 48.12 & 39.78 \\
Tent & 25.41 & 30.49 & 29.62 & 33.85 & 29.05 & 31.46 & 17.75 & 54.49 & 53.52 & \underline{62.54} & \textbf{62.77} & 44.79 & 44.90 & 27.96 & 48.12 & 39.78 \\
EATA & 25.43 & 30.51 & 29.65 & 33.85 & 29.07 & 31.47 & 17.76 & 54.49 & 53.54 & 62.54 & 62.76 & 44.81 & 44.90 & 28.02 & 48.13 & 39.80 \\
SAR & 25.40 & 30.48 & 29.61 & 33.87 & 29.05 & 31.48 & 17.76 & 54.50 & 53.52 & \textbf{62.54} & \underline{62.76} & 44.78 & 44.90 & 27.97 & 48.12 & 39.78 \\
SPA & 24.67 & 30.89 & \underline{31.07} & \textbf{35.12} & \underline{32.88} & \underline{33.30} & \underline{19.02} & \underline{54.87} & \underline{53.78} & 62.47 & 62.53 & 47.38 & 48.33 & 39.01 & 49.33 & 41.64 \\
WHW & 24.32 & 29.26 & 28.88 & 26.29 & 26.30 & 29.82 & 16.57 & 50.33 & 49.02 & 59.06 & 60.08 & 50.19 & 49.81 & \underline{47.53} & 47.41 & 39.66 \\
FATE & \textbf{33.22} & \textbf{38.03} & \textbf{36.78} & \underline{34.94} & \textbf{36.14} & \textbf{33.64} & \textbf{19.08} & \textbf{55.47} & \textbf{54.29} & 62.49 & 61.08 & \underline{50.29} & \underline{50.18} & 45.37 & \textbf{51.45} & \textbf{44.16} \\
F+W & \underline{26.78} & \underline{32.28} & 30.92 & 30.42 & 30.94 & 33.11 & 18.61 & 52.72 & 50.67 & 60.82 & 61.38 & \textbf{52.99} & \textbf{50.84} & \textbf{49.43} & \underline{49.56} & \underline{42.10} \\
\bottomrule
\end{tabular}
}
\caption{Per-domain detection AP on COCO-C, COCO-O, and Pascal-C with DINOv3.}
\label{tab:detail-det-dinov3_vitb16}
\end{table*}
\begin{table*}[t]
\centering
{\footnotesize
\renewcommand{\arraystretch}{1.32}
\setlength{\tabcolsep}{2.8pt}
\begin{tabular}{@{}lcccccccccccccccc@{}}
\toprule
\multicolumn{17}{c}{\itshape COCO-C, severity 5} \\
Method & Gau. & Sho. & Imp. & Def. & Gls. & Mot. & Zoo. & Sno. & Fro. & Fog & Bri. & Con. & Ela. & Pix. & JPG & Avg. \\
\midrule
NoAd. & 5.18 & 6.46 & 5.85 & 15.58 & 12.44 & 14.51 & 4.96 & 23.91 & 26.39 & 34.92 & 36.96 & 9.69 & 26.07 & 8.73 & 17.59 & 16.62 \\
Tent & 5.16 & 6.43 & 5.81 & 15.53 & 12.40 & 14.49 & 4.94 & 23.90 & 26.37 & 34.88 & 36.96 & 9.63 & 26.06 & 8.68 & 17.56 & 16.59 \\
EATA & 5.19 & 6.49 & 5.87 & 15.44 & 12.29 & 14.31 & 4.91 & 23.85 & 26.32 & 34.80 & 36.87 & 9.75 & 25.91 & 8.76 & 17.51 & 16.55 \\
SAR & 5.18 & 6.46 & 5.85 & 15.58 & 12.44 & 14.51 & 4.96 & 23.91 & 26.39 & 34.92 & 36.96 & 9.69 & 26.07 & 8.73 & 17.59 & 16.62 \\
SPA & 5.22 & 6.49 & 5.87 & 15.60 & 12.35 & 14.51 & 4.99 & 23.87 & 26.38 & 34.96 & \textbf{37.02} & 9.68 & 26.16 & 9.07 & 17.51 & 16.65 \\
WHW & \underline{8.32} & \underline{8.57} & \underline{10.04} & \underline{16.03} & \underline{17.46} & \underline{16.33} & \textbf{7.18} & \underline{26.39} & \underline{28.31} & \underline{35.47} & 36.73 & \underline{18.93} & \underline{29.94} & \textbf{27.41} & \textbf{25.20} & \underline{20.82} \\
FATE & 5.58 & 6.91 & 6.65 & 15.82 & 13.44 & 14.63 & 5.19 & 24.31 & 26.49 & 34.66 & 36.64 & 11.24 & 26.37 & 10.04 & 18.35 & 17.09 \\
F+W & \textbf{8.75} & \textbf{9.79} & \textbf{10.41} & \textbf{16.62} & \textbf{17.56} & \textbf{16.36} & \underline{7.07} & \textbf{26.46} & \textbf{28.57} & \textbf{35.66} & \underline{37.01} & \textbf{19.88} & \textbf{29.94} & \underline{27.12} & \underline{24.93} & \textbf{21.07} \\
\bottomrule
\end{tabular}

\vspace{3.0em}

\setlength{\tabcolsep}{7.0pt}
\begin{tabular}{@{}lccccccc@{}}
\toprule
\multicolumn{8}{c}{\itshape COCO-O} \\
Method & Cartoon & Handmade & Painting & Sketch & Tattoo & Weather & Mean \\
\midrule
NoAd. & 21.78 & 20.15 & 35.18 & 11.25 & 8.86 & 36.78 & 22.33 \\
Tent & 21.75 & 20.10 & 35.19 & 11.23 & 8.85 & 36.80 & 22.32 \\
EATA & 21.89 & 20.06 & 35.30 & 11.24 & 8.86 & 36.79 & 22.36 \\
SAR & 21.78 & 20.15 & 35.18 & 11.25 & 8.86 & 36.78 & 22.33 \\
SPA & 21.85 & 20.11 & 35.26 & 11.30 & 8.83 & 36.94 & 22.38 \\
WHW & \underline{22.71} & \textbf{21.91} & \textbf{35.82} & \textbf{14.41} & \textbf{13.76} & \textbf{37.34} & \textbf{24.33} \\
FATE & 22.06 & 20.28 & 35.34 & 11.24 & 8.79 & \underline{37.17} & 22.48 \\
F+W & \textbf{23.71} & \underline{21.42} & \underline{35.81} & \underline{13.90} & \underline{11.83} & 37.11 & \underline{23.96} \\
\bottomrule
\end{tabular}

\vspace{3.0em}

\setlength{\tabcolsep}{2.8pt}
\begin{tabular}{@{}lcccccccccccccccc@{}}
\toprule
\multicolumn{17}{c}{\itshape Pascal-C, severity 5} \\
Method & Gau. & Sho. & Imp. & Def. & Gls. & Mot. & Zoo. & Sno. & Fro. & Fog & Bri. & Con. & Ela. & Pix. & JPG & Avg. \\
\midrule
NoAd. & 8.27 & 12.71 & 10.35 & \underline{26.78} & 19.80 & 25.13 & 12.35 & 41.47 & 42.77 & \underline{52.38} & \textbf{56.04} & 18.02 & 37.71 & 5.74 & 22.24 & 26.12 \\
Tent & 8.16 & 12.63 & 10.24 & \textbf{26.79} & 19.76 & 25.08 & 12.31 & 41.39 & 42.73 & 52.30 & \underline{55.99} & 17.91 & 37.60 & 5.70 & 22.12 & 26.05 \\
EATA & 8.26 & 12.70 & 10.33 & 26.67 & 19.74 & 24.97 & 12.29 & 41.21 & 42.46 & 51.75 & 55.41 & 18.06 & 37.38 & 5.72 & 22.16 & 25.94 \\
SAR & 8.27 & 12.71 & 10.35 & \underline{26.78} & 19.80 & 25.13 & 12.35 & 41.47 & 42.77 & \underline{52.38} & \textbf{56.04} & 18.02 & 37.71 & 5.74 & 22.24 & 26.12 \\
SPA & 8.21 & 12.67 & 10.17 & 26.32 & 18.55 & 24.45 & 12.19 & 40.83 & 42.22 & 52.04 & 55.48 & 17.32 & 37.28 & 5.78 & 21.83 & 25.69 \\
WHW & \underline{13.56} & \underline{17.01} & \underline{16.15} & 25.32 & \underline{25.94} & \underline{26.93} & \underline{15.87} & \underline{42.39} & \underline{43.23} & 51.56 & 54.90 & \underline{31.47} & \underline{46.00} & \textbf{40.11} & \underline{36.32} & \underline{32.45} \\
FATE & 7.90 & 13.15 & 10.88 & 26.71 & 20.47 & 25.16 & 12.86 & 41.67 & 42.64 & 51.42 & 55.04 & 19.97 & 38.11 & 5.69 & 22.87 & 26.30 \\
F+W & \textbf{14.11} & \textbf{18.21} & \textbf{17.71} & 26.55 & \textbf{26.97} & \textbf{27.63} & \textbf{16.51} & \textbf{43.60} & \textbf{44.81} & \textbf{52.97} & 55.58 & \textbf{33.84} & \textbf{46.73} & \underline{39.70} & \textbf{37.43} & \textbf{33.49} \\
\bottomrule
\end{tabular}
}
\caption{Per-domain detection AP on COCO-C, COCO-O, and Pascal-C with DINOv2.}
\label{tab:detail-det-dinov2_vitb14}
\end{table*}
\begin{table*}[t]
\centering
{\footnotesize
\renewcommand{\arraystretch}{1.32}
\setlength{\tabcolsep}{2.8pt}
\begin{tabular}{@{}lcccccccccccccccc@{}}
\toprule
\multicolumn{17}{c}{\itshape COCO-C, severity 5} \\
Method & Gau. & Sho. & Imp. & Def. & Gls. & Mot. & Zoo. & Sno. & Fro. & Fog & Bri. & Con. & Ela. & Pix. & JPG & Avg. \\
\midrule
NoAd. & 10.64 & 13.15 & 11.41 & 17.72 & 15.82 & 17.14 & 5.02 & 22.48 & 24.43 & 34.57 & 35.34 & 19.10 & 22.75 & 22.85 & 26.85 & 19.95 \\
Tent & 10.64 & 13.15 & 11.41 & 17.71 & 15.78 & 17.10 & 5.01 & 22.44 & 24.42 & 34.54 & 35.32 & 19.13 & 22.71 & 22.86 & 26.82 & 19.94 \\
EATA & 10.63 & 13.16 & 11.41 & 17.71 & 15.79 & 17.11 & 5.01 & 22.46 & 24.44 & 34.57 & 35.33 & 19.15 & 22.74 & 22.87 & 26.84 & 19.95 \\
SAR & 10.64 & 13.15 & 11.41 & 17.72 & 15.82 & 17.14 & 5.02 & 22.48 & 24.43 & 34.57 & 35.34 & 19.10 & 22.75 & 22.85 & 26.85 & 19.95 \\
SPA & 10.79 & 13.33 & 11.58 & 17.88 & 16.09 & 17.24 & 5.01 & 22.67 & 24.63 & 34.63 & 35.34 & 19.95 & 23.05 & 23.04 & 26.84 & 20.14 \\
WHW & \underline{13.20} & \underline{15.11} & \underline{13.92} & \underline{19.31} & \underline{20.78} & \underline{18.16} & \underline{7.04} & \underline{25.07} & \underline{26.24} & \underline{35.29} & \underline{35.35} & \underline{25.46} & \textbf{28.08} & \underline{30.19} & \underline{28.99} & \underline{22.81} \\
FATE & 13.06 & 15.09 & 13.79 & 18.85 & 19.50 & 17.20 & 5.87 & 23.46 & 24.92 & 34.35 & 34.11 & 22.95 & 25.05 & 26.58 & 27.18 & 21.46 \\
F+W & \textbf{13.70} & \textbf{15.40} & \textbf{14.48} & \textbf{19.43} & \textbf{20.85} & \textbf{18.27} & \textbf{7.13} & \textbf{25.17} & \textbf{26.35} & \textbf{35.36} & \textbf{35.39} & \textbf{26.10} & \underline{28.01} & \textbf{30.23} & \textbf{29.07} & \textbf{23.00} \\
\bottomrule
\end{tabular}

\vspace{3.0em}

\setlength{\tabcolsep}{7.0pt}
\begin{tabular}{@{}lccccccc@{}}
\toprule
\multicolumn{8}{c}{\itshape COCO-O} \\
Method & Cartoon & Handmade & Painting & Sketch & Tattoo & Weather & Mean \\
\midrule
NoAd. & 25.43 & 27.04 & 39.59 & 14.00 & 15.37 & 36.90 & 26.39 \\
Tent & 25.45 & 27.04 & 39.58 & 13.96 & 15.36 & 36.92 & 26.39 \\
EATA & 25.46 & 27.06 & 39.58 & 13.98 & 15.37 & 36.91 & 26.39 \\
SAR & 25.43 & 27.04 & 39.59 & 14.00 & 15.37 & 36.90 & 26.39 \\
SPA & 25.54 & 27.27 & \underline{39.70} & 14.01 & 15.53 & 36.98 & 26.50 \\
WHW & \underline{25.72} & \underline{27.80} & 39.68 & \underline{16.81} & \textbf{19.30} & \underline{37.28} & \underline{27.76} \\
FATE & 25.70 & 26.76 & 39.34 & 14.13 & 15.79 & 36.57 & 26.38 \\
F+W & \textbf{26.10} & \textbf{27.85} & \textbf{39.98} & \textbf{17.09} & \underline{19.29} & \textbf{37.41} & \textbf{27.95} \\
\bottomrule
\end{tabular}

\vspace{3.0em}

\setlength{\tabcolsep}{2.8pt}
\begin{tabular}{@{}lcccccccccccccccc@{}}
\toprule
\multicolumn{17}{c}{\itshape Pascal-C, severity 5} \\
Method & Gau. & Sho. & Imp. & Def. & Gls. & Mot. & Zoo. & Sno. & Fro. & Fog & Bri. & Con. & Ela. & Pix. & JPG & Avg. \\
\midrule
NoAd. & 17.29 & 23.38 & 18.95 & 32.24 & 25.97 & 31.96 & 13.94 & 44.71 & 45.27 & 55.87 & \textbf{58.27} & 36.21 & 35.94 & 36.57 & 44.11 & 34.71 \\
Tent & 17.28 & 23.35 & 18.92 & 32.20 & 25.92 & 31.90 & 13.92 & 44.67 & 45.24 & 55.80 & 58.20 & 36.21 & 35.84 & 36.49 & 44.09 & 34.67 \\
EATA & 17.28 & 23.38 & 18.94 & 32.21 & 25.95 & 31.93 & 13.94 & 44.69 & 45.25 & 55.83 & \underline{58.21} & 36.21 & 35.90 & 36.52 & 44.08 & 34.69 \\
SAR & 17.29 & 23.38 & 18.95 & 32.24 & 25.97 & 31.96 & 13.94 & 44.71 & 45.27 & 55.87 & \textbf{58.27} & 36.21 & 35.94 & 36.57 & 44.11 & 34.71 \\
SPA & 17.78 & 23.79 & 19.47 & 32.55 & 26.39 & 32.10 & 14.19 & 44.86 & 45.51 & \underline{55.91} & 58.12 & 37.45 & 36.30 & 37.23 & 44.15 & 35.05 \\
WHW & 21.33 & 26.33 & 20.86 & 31.61 & \underline{34.07} & 31.50 & \underline{17.44} & 45.19 & 45.62 & 55.11 & 57.61 & \underline{43.78} & \underline{46.97} & \underline{48.61} & \underline{48.18} & 38.28 \\
FATE & \textbf{22.19} & \textbf{28.20} & \textbf{24.88} & \textbf{35.39} & 33.66 & \textbf{33.34} & 16.66 & \textbf{46.89} & \textbf{47.07} & \textbf{56.33} & 57.93 & 43.43 & 42.49 & 45.78 & 47.33 & \underline{38.77} \\
F+W & \underline{21.33} & \underline{27.17} & \underline{23.10} & \underline{32.80} & \textbf{34.83} & \underline{32.46} & \textbf{17.95} & \underline{45.81} & \underline{46.33} & 55.64 & 57.93 & \textbf{45.55} & \textbf{47.09} & \textbf{49.16} & \textbf{48.55} & \textbf{39.05} \\
\bottomrule
\end{tabular}
}
\caption{Per-domain detection AP on COCO-C, COCO-O, and Pascal-C with BEiT.}
\label{tab:detail-det-beit_base_patch16}
\end{table*}
\begin{table*}[t]
\centering
{\footnotesize
\renewcommand{\arraystretch}{1.32}
\setlength{\tabcolsep}{2.8pt}
\begin{tabular}{@{}lcccccccccccccccc@{}}
\toprule
\multicolumn{17}{c}{\itshape COCO-C, severity 5} \\
Method & Gau. & Sho. & Imp. & Def. & Gls. & Mot. & Zoo. & Sno. & Fro. & Fog & Bri. & Con. & Ela. & Pix. & JPG & Avg. \\
\midrule
NoAd. & 4.72 & 5.88 & 5.17 & 13.14 & 11.73 & 12.42 & 4.37 & 20.58 & 23.73 & 32.12 & 34.60 & 3.51 & 25.63 & 11.59 & 19.46 & 15.24 \\
Tent & 4.68 & 5.84 & 5.13 & 13.11 & 11.69 & 12.41 & 4.34 & 20.59 & 23.70 & 32.10 & \underline{34.61} & 3.47 & 25.58 & 11.55 & 19.43 & 15.22 \\
EATA & 4.73 & 5.90 & 5.20 & 12.66 & 11.32 & 11.91 & 4.20 & 20.33 & 23.47 & 31.76 & 34.08 & 3.52 & 25.18 & 11.47 & 19.27 & 15.00 \\
SAR & 4.72 & 5.88 & 5.17 & 13.14 & 11.73 & 12.42 & 4.37 & 20.58 & 23.73 & 32.12 & 34.60 & 3.51 & 25.63 & 11.59 & 19.46 & 15.24 \\
SPA & 4.76 & 5.94 & 5.27 & 13.26 & 11.92 & 12.44 & 4.44 & 20.60 & 23.66 & 32.37 & 34.59 & 3.61 & 25.60 & 11.85 & 19.37 & 15.31 \\
WHW & \underline{5.48} & \underline{7.44} & \textbf{6.73} & \textbf{14.29} & \underline{15.73} & \underline{14.11} & \underline{5.90} & \underline{23.05} & \textbf{25.23} & \textbf{33.22} & \textbf{34.83} & \textbf{11.86} & \underline{28.23} & \underline{23.32} & \underline{23.43} & \underline{18.19} \\
FATE & 5.03 & 6.34 & 5.48 & 13.49 & 12.69 & 12.71 & 4.48 & 20.97 & 23.95 & 32.38 & 34.59 & 3.92 & 25.68 & 12.10 & 19.99 & 15.59 \\
F+W & \textbf{6.06} & \textbf{7.93} & \underline{6.57} & \underline{14.11} & \textbf{15.94} & \textbf{14.40} & \textbf{6.22} & \textbf{23.05} & \underline{25.05} & \underline{32.93} & 34.46 & \underline{10.71} & \textbf{28.74} & \textbf{25.87} & \textbf{24.54} & \textbf{18.44} \\
\bottomrule
\end{tabular}

\vspace{3.0em}

\setlength{\tabcolsep}{7.0pt}
\begin{tabular}{@{}lccccccc@{}}
\toprule
\multicolumn{8}{c}{\itshape COCO-O} \\
Method & Cartoon & Handmade & Painting & Sketch & Tattoo & Weather & Mean \\
\midrule
NoAd. & 18.61 & 19.65 & 32.29 & 11.80 & 9.76 & 33.21 & 20.89 \\
Tent & 18.58 & 19.63 & 32.29 & 11.79 & 9.74 & 33.22 & 20.87 \\
EATA & 18.66 & 19.65 & 32.33 & 11.78 & 9.76 & 33.20 & 20.90 \\
SAR & 18.61 & 19.65 & 32.29 & 11.80 & 9.76 & 33.21 & 20.89 \\
SPA & 18.49 & 19.73 & 32.29 & 11.74 & 9.71 & 33.15 & 20.85 \\
WHW & \underline{20.27} & \underline{19.94} & \underline{32.54} & \underline{12.67} & \underline{11.43} & 33.25 & \underline{21.68} \\
FATE & 18.23 & 19.59 & 32.15 & 11.75 & 9.78 & \textbf{33.99} & 20.91 \\
F+W & \textbf{21.23} & \textbf{20.15} & \textbf{33.16} & \textbf{13.79} & \textbf{13.50} & \underline{33.40} & \textbf{22.54} \\
\bottomrule
\end{tabular}

\vspace{3.0em}

\setlength{\tabcolsep}{2.8pt}
\begin{tabular}{@{}lcccccccccccccccc@{}}
\toprule
\multicolumn{17}{c}{\itshape Pascal-C, severity 5} \\
Method & Gau. & Sho. & Imp. & Def. & Gls. & Mot. & Zoo. & Sno. & Fro. & Fog & Bri. & Con. & Ela. & Pix. & JPG & Avg. \\
\midrule
NoAd. & 5.46 & 8.52 & 6.12 & 22.90 & 19.56 & 21.60 & 11.79 & 37.93 & 39.13 & 47.67 & 53.15 & 6.49 & 38.87 & 8.68 & 25.54 & 23.56 \\
Tent & 5.33 & 8.37 & 5.97 & 22.89 & 19.52 & 21.56 & 11.73 & 37.92 & 39.10 & 47.60 & \underline{53.17} & 6.46 & 38.84 & 8.65 & 25.48 & 23.51 \\
EATA & 5.44 & 8.48 & 6.09 & 22.28 & 19.02 & 21.06 & 11.67 & 37.48 & 38.46 & 46.60 & 51.87 & 6.49 & 38.24 & 8.62 & 25.31 & 23.14 \\
SAR & 5.46 & 8.52 & 6.12 & 22.90 & 19.56 & 21.60 & 11.79 & 37.93 & 39.13 & 47.67 & 53.15 & 6.49 & 38.87 & 8.68 & 25.54 & 23.56 \\
SPA & 5.47 & 8.52 & 6.20 & 22.07 & 18.85 & 21.04 & 11.49 & 37.01 & 38.47 & 47.33 & 52.76 & 6.61 & 37.31 & 8.79 & 25.07 & 23.13 \\
WHW & \underline{8.65} & \textbf{13.90} & \underline{11.00} & \textbf{23.14} & \textbf{25.32} & \underline{23.96} & \underline{15.27} & \textbf{39.97} & \textbf{40.72} & \textbf{48.20} & 52.85 & \textbf{19.39} & \underline{44.45} & \underline{28.74} & \underline{33.77} & \underline{28.62} \\
FATE & 4.88 & 8.47 & 4.68 & \underline{23.09} & 21.73 & 22.07 & 11.71 & \underline{38.51} & 39.62 & 47.88 & \textbf{53.42} & 6.60 & 39.27 & 6.63 & 25.46 & 23.60 \\
F+W & \textbf{8.93} & \underline{13.51} & \textbf{11.19} & 22.29 & \underline{24.88} & \textbf{24.76} & \textbf{15.85} & 38.47 & \underline{40.46} & \underline{48.18} & 53.13 & \underline{17.30} & \textbf{44.92} & \textbf{37.57} & \textbf{37.10} & \textbf{29.24} \\
\bottomrule
\end{tabular}
}
\caption{Per-domain detection AP on COCO-C, COCO-O, and Pascal-C with iBOT.}
\label{tab:detail-det-ibot_vitb16}
\end{table*}

\end{document}